\documentclass{article}

\PassOptionsToPackage{table}{xcolor}
\usepackage{geoloc_preprint,times}

\usepackage[utf8]{inputenc}
\usepackage[T1]{fontenc}
\usepackage{hyperref}
\usepackage{url}
\usepackage{booktabs}
\usepackage{amsfonts}
\usepackage{amsmath}
\usepackage{amssymb}
\usepackage{amsthm}
\usepackage{mathtools}
\usepackage{nicefrac}
\usepackage{microtype}
\usepackage{xcolor}
\usepackage{caption}
\usepackage[normalem]{ulem}
\usepackage{pifont}
\usepackage{multirow}
\DeclareCaptionFont{sevenpt}{\fontsize{7pt}{8.5pt}\selectfont}
\usepackage{wrapfig}
\usepackage{enumitem}
\usepackage{placeins}
\usepackage{overpic}

\let\cite\citep
\setcitestyle{citesep={,},yysep={,}}

\title{Rethinking Cross-View Geo-Localization: A Probabilistic Motivation}

\newcommand{\affilmark}[1]{\raisebox{0.6ex}{\fontsize{7}{8}\selectfont #1}}
\author{%
  \textbf{Zonglin Lyu}\affilmark{1}\quad
  \textbf{Xiaohan Zhang}\affilmark{2}\quad
  \textbf{Yancheng Zhang}\affilmark{1}\\[0.25em]
  \textbf{Guangyu Sun}\affilmark{1}\quad
  \textbf{Safwan Wshah}\affilmark{2}\quad
  \textbf{Chen Chen}\affilmark{1}\\[0.35em]
  \small
  \affilmark{1}University of Central Florida\quad
  \affilmark{2}University of Vermont
}
\hypersetup{
  pdftitle={Rethinking Cross-View Geo-Localization: A Probabilistic Motivation},
  pdfauthor={Zonglin Lyu, Xiaohan Zhang, Yancheng Zhang, Guangyu Sun, Safwan Wshah, Chen Chen},
  colorlinks=true, linkcolor=black, citecolor=black, urlcolor=blue,
  bookmarksdepth=2
}

\begin{document}

\maketitle \begingroup\setlength{\parskip}{3pt}

\begin{abstract}
Cross-view geo-localization (CVGL) matches a street-view query, typically a panorama, to a geo-tagged satellite reference image of the same location. Existing methods primarily address the severe viewpoint gap between the two modalities, but pay much less attention to appearance variation caused by weather and daylight. We model a CVGL image as $x=\Phi(z,v,a,\xi)$, where $\Phi$ is an image formation function and $z$ denotes location-preserving content, $v$ viewpoint, $a$ appearance, and $\xi$ residual nuisance. This formulation clarifies the learning objective: preserve information about $z$ while reducing sensitivity to the remaining factors. This probabilistic view motivates ProbInfoNCE, which replaces the shared temperature in InfoNCE with a learned pair-dependent scale to account for sample-dependent ambiguity during training. We also introduce CAV-Geo, a large-scale global dataset with appearance variation, with 256K street-view locations and 440K satellite-view images. CAV-Geo further includes a cross-continental split designed to evaluate out-of-distribution generalization. It is the largest CVGL benchmark with explicit weather and daylight variation, and its cross-continental protocol provides a substantially more challenging evaluation setting than existing standard splits. With the same DINOv3 initialization, ProbInfoNCE improves R@1 over InfoNCE by $5.1\%$ on VIGOR cross-area and $13.6\%$ on CVACT$\rightarrow$CVUSA. Appearance augmentation with dual-matrix training and query-to-query alignment further improves R@1 on original VIGOR cross-area queries by $3.0\%$ relative to ProbInfoNCE trained without appearance augmentation. All percentage gains in this paper are computed as ratios to their stated baselines. Project is available \href{https://zonglinl.github.io/ProbInfoNCE/}{here}.
\end{abstract}

\section{Introduction}

Cross-view geo-localization (CVGL) estimates the location of street-view images, usually panoramas, by matching them against a reference database of geo-tagged satellite imagery~\cite{survey}. CVGL is usually optimized by contrastive objectives such as InfoNCE~\cite{oord2018representation,deuser2023sample4geo}, which bring matching latent embeddings closer while pushing unmatched pairs apart. Unlike same-view geo-localization~\cite{berton2022rethinking}, CVGL introduces a drastic geometric mismatch: a positive query-reference pair corresponds to the same place but is observed from radically different viewpoints, such as ground and aerial views. Beyond this viewpoint difference, a significant practical challenge arises from environmental domain shifts, yet most recent CVGL methods~\cite{GeoDTR,zhang2026geo,panorama-bev,deuser2023sample4geo,zhu2021vigor} assume both views are captured under ideal, clear-weather conditions. However, real-world ground query images are frequently subject to appearance variations due to weather and daylight. Consequently, the CVGL model must robustly match the distorted ground query to the reference satellite imagery despite these variations, which remains a primary hurdle for reliable real-world localization.

To reason about this challenge, we consider CVGL image formation in terms of location-preserving content, viewpoint, appearance, and other nuisance factors. Specifically, \uline{we write the image formation process as $x = \Phi(z,v,a,\xi)$ to provide a probabilistic motivation for our training design}, where $z$ denotes location-preserving content, $v$ viewpoint, $a$ appearance, and $\xi$ residual nuisance. A positive query--reference pair shares a location, so its expected squared embedding distance measures the feature disagreement that retrieval must overcome. Under conditional independence, this distance decomposes into \textbf{query-side variation}, \textbf{reference-side variation}, and \textbf{cross-view mismatch} (Section~\ref{sec:setup}). While the cross-view mismatch is the standard problem that CVGL handles, the other two terms are often overlooked. The query-side and reference-side variation can be due to $v,a,\xi$. For example, the variation in viewpoint $v$ can be the result of the FOV of the camera or whether an equirectangular panorama or perspective crops are used~\cite{zhang2026geo}. The variation in appearance $a$ alters texture and color statistics across weather or times of day. The residual nuisance $\xi$ captures other domain-specific artifacts such as the camera sensor. None of these factors changes the location $z$, but each relates to the difficulty of retrieval.

\begin{figure}
\centering
\vspace{-7mm}
\begingroup
\newcommand{\fixref}[4]{\put(#1,#2){\color[rgb]{1,1,0.898}\rule{0.75945\unitlength}{1.22540\unitlength}}\put(#3,#4){\color{black}\scalebox{0.4295}{\fontsize{10}{10}\selectfont$r$}}}
\begin{overpic}[width=0.93\textwidth]{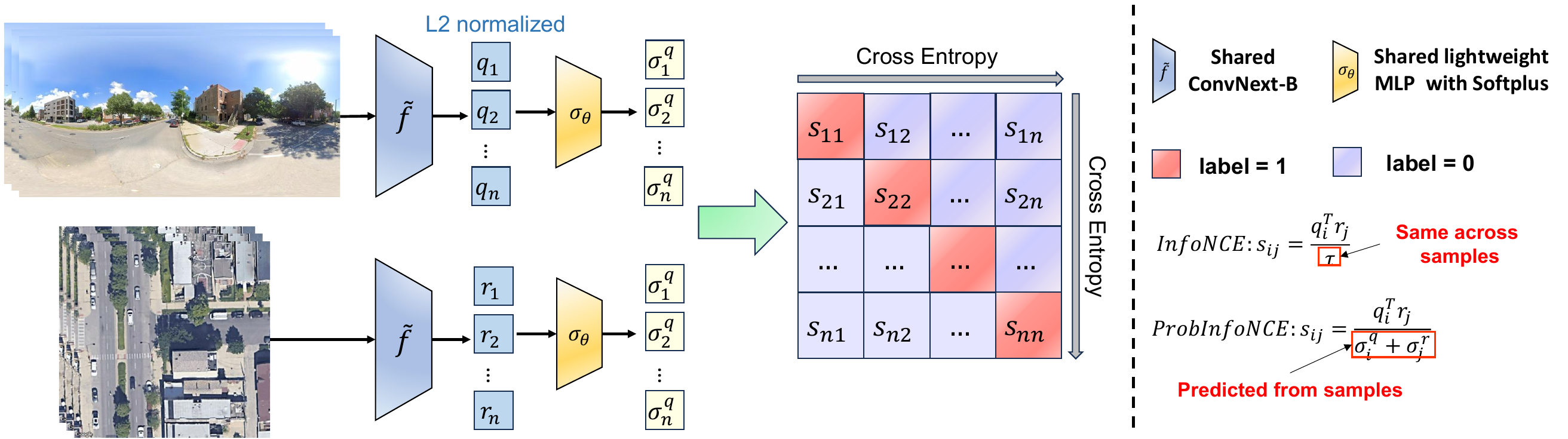}
\fixref{42.301587}{9.838095}{42.333333}{10.127784}
\fixref{42.301587}{6.788413}{42.333333}{7.078102}
\fixref{42.301587}{1.763651}{42.333333}{2.053340}
\put(86.24,4.50){\color{white}\rule{9.1\unitlength}{4.8\unitlength}}
\put(90.30,7.6971){\makebox[0pt][c]{\color{black}\scalebox{0.529}{\fontsize{10}{10}\selectfont$q_i^T r_j$}}}
\put(86.366,5.4971){\color{black}\resizebox{7.82\unitlength}{!}{$\sigma_i^q+\sigma_j^r+\epsilon$}}
\put(86.3579,6.9334){\color{black}\rule{7.90\unitlength}{0.09524\unitlength}}
\put(86.2206,4.6032){\color[rgb]{1,0.2,0}\linethickness{0.11905\unitlength}\framebox(8.20,2.2210){}}
\end{overpic}
\endgroup
\vspace{-2mm}
\captionof{figure}{Illustration of our model structure (\textbf{left}) and comparison between InfoNCE and ProbInfoNCE (\textbf{right}). Standard InfoNCE applies cross-entropy losses to cosine similarities scaled by a learnable $\tau$ shared across all samples. We predict the scales in a sample-adaptive way via a lightweight MLP to handle query-side and reference-side variation.\vspace{-8mm}
}
\label{fig:teaser}
\end{figure}

This perspective clarifies the role of common methodologies. Hard negative mining~\cite{deuser2023sample4geo} encourages separation from confusable reference locations. Recent methods such as PanoBEV~\cite{panorama-bev} and Geo$^2$~\cite{zhang2026geo} tackle the internal viewpoint variation of the query by introducing new views simulated by image transforms (details in Section~\ref {sec:setup}). However, these approaches mainly handle variation through data sampling or deterministic transformations, rather than explicitly modeling the reliability of individual samples. This is important because many recent CVGL methods are optimized with contrastive objectives such as InfoNCE~\cite{oord2018representation,deuser2023sample4geo}, where a single temperature is shared by all query-reference pairs. Such a shared-temperature formulation does not explicitly account for sample-dependent ambiguity, even though some images may be intrinsically more ambiguous due to variations in viewpoint, appearance, or residual nuisance factors. For example, a query may be degraded by adverse weather, low illumination, or camera artifacts. Motivated by this observation, we propose \textbf{ProbInfoNCE}, \textit{a sample-adaptive contrastive loss} that learns pair-dependent temperatures to account for query-side and reference-side ambiguity during training.
As shown in Fig.~\ref{fig:teaser}, we retain deterministic query and reference embeddings and learn scalar scores to modulate their contrastive similarities. Specifically, a lightweight MLP with a softplus activation predicts individual scores, $\sigma^q_i$ and $\sigma^r_j$, from the extracted features. $\sigma^q_i + \sigma^r_j + \varepsilon$ is used as the temperature of InfoNCE loss, where $\varepsilon>0$ ensures numerical stability (details in Section~\ref{sec:probinfonce}).

The same perspective also highlights a crucial limitation of existing CVGL datasets. The query images are collected during the day \uline{under well-lit, clear weather conditions}, resulting in a lack of variation in appearance $a$, whereas real-world applications usually encounter changes in weather and daylight. \uline{Clear-weather daytime evaluation alone does not establish robustness to weather and daylight changes}. Collecting real observations of the same locations across these conditions is extremely challenging, requiring repeated, geographically aligned acquisition. Recent work~\cite{zhang2024benchmarking} attempted to address this by applying simple synthetic augmentations to simulate environmental degradations, but failed to synthesize photorealistic ground imagery under severe weather conditions. Diffusion-based editing~\cite{ddpm,stable,labs2025flux1kontextflowmatching} can generate photorealistic weather and daylight variants. We assess whether the edits preserve location cues using visual inspection, SIFT, CLIP, and DINOv3 comparisons (Appendix~\ref{appendix:simialrity}). \uline{We use these variants for appearance augmentation, providing same-location positives under different weather and daylight conditions to encourage robustness to query-side variation}. Moreover, we curate a global dataset based on VIGOR~\cite{zhu2021vigor} and DRESS~\cite{xia2025cross} to include 11 cities from all inhabited continents and introduce a cross-continental setting (see Tab.~\ref{tab:dataset}).

\textbf{Contribution.} \textbf{(1) Probabilistic interpretation framework.} We introduce a probabilistic framework for interpreting query-side variation, reference-side variation, and cross-view mismatch in CVGL (Section~\ref{sec:setup}). It clarifies the roles of existing methods and motivates ProbInfoNCE and appearance augmentation. \textbf{(2) Sample-adaptive contrastive loss.} We propose ProbInfoNCE, which learns pair-dependent temperatures with deterministic embeddings. \uline{Compared with InfoNCE using the same DINOv3 initialization}, ProbInfoNCE improves R@1 by \textbf{5.1}\% on VIGOR cross-area and \textbf{13.6}\% on CVACT$\rightarrow$CVUSA (Section~\ref{sec:ablation} and Appendix~\ref{appendix:ablate}). \textbf{(3) Appearance augmentation.} We propose appearance augmentation to introduce weather and daylight changes, enhancing R@1 on VIGOR cross-area by \textbf{3.0}\% (Section~\ref{sec:ablation}). \textbf{(4) Global dataset with appearance variation.} Based on VIGOR~\cite{zhu2021vigor} and DRESS~\cite{xia2025cross}, we introduce CAV-Geo, a global \textbf{C}ross-view \textbf{A}ppearance \textbf{V}ariation \textbf{Geo}-localization dataset with weather and daylight variation and a challenging cross-continental split. All percentage improvements are relative to the stated baseline: $(m_{\mathrm{new}}-m_{\mathrm{base}})/m_{\mathrm{base}}\times100\%$.

\section{Related Works}

\textbf{Cross-view geo-localization.}
Cross-view geo-localization aims to identify, for a given query street-view image, the satellite image in a reference set that corresponds to the same location. Most prior work focuses on reducing the severe geometric gap between ground imagery and aerial imagery. Early methods exploit approximate azimuth correspondence between the two views~\cite{SAFA,l2ltr,DSM,GeoDTR,geodtr+,zhu2021vigor,transgeo}. For instance, SAFA~\cite{SAFA} applies a polar transform to warp aerial images toward the panoramic domain and then aggregates multiple spatial embeddings, while GeoDTR~\cite{GeoDTR,geodtr+} explicitly disentangles geometric layout descriptors from raw appearance features to improve same-area and cross-area generalization. Moreover, TransGeo~\cite{transgeo} and L2LTR~\cite{l2ltr} introduced the transformer architecture to capture the global correspondence between two views. Another line of work couples retrieval with cross-view generation: CDE~\cite{toker2021coming} jointly learns satellite-to-street synthesis and localization in a multi-task architecture, showing that synthesis can regularize retrieval features. More recent methods simplify or enrich the retrieval pipeline in different ways. Sample4Geo~\cite{deuser2023sample4geo} relies on symmetric InfoNCE with hard negative sampling in a lightweight retrieval framework. Building upon that, PanoBEV~\cite{panorama-bev} converts panoramas into bird's-eye-view representations and performs collaborative retrieval with both street-view and BEV branches. Geo$^2$~\cite{zhang2026geo} further leverages geometric foundation models such as VGGT~\cite{wang2025vggt} to build a shared geometry-aware latent space and jointly address geo-localization and bidirectional cross-view synthesis.

\noindent \textbf{CVGL under appearance changes.} Compared with geometric alignment, robustness to appearance shift remains much less explored. \citet{zhang2024benchmarking} provide a robustness benchmark by introducing 16 corruption types on CVUSA and CVACT, revealing substantial degradation under adverse weather and sensor noise. These benchmarks are valuable for robustness evaluation, but they are synthesized corruption benchmarks rather than semantically consistent edited image pairs. Recent advances in diffusion models make such editing increasingly practical. DDPM~\cite{ddpm} and Stable Diffusion~\cite{stable} establish high-fidelity generative backbones. ControlNet~\cite{control} enables spatially conditioned generation from controls such as depth, edges, segmentation, and even in/out-painting. More recent methods~\cite{li2024controlnet++,lyu2025cpo,li2025superedit} improve conditional faithfulness and supervision quality for image-conditioned generation and editing. In addition, FLUX.1 Kontext~\cite{labs2025flux1kontextflowmatching} unifies image generation and editing in a single flow-matching framework with strong context preservation. These advances suggest that modern diffusion-based editing is a more suitable tool than pattern-based corruption for introducing realistic weather and daylight variation while preserving scene structure.

\noindent \textbf{Adaptive contrastive temperatures.} Prior works learn input-dependent temperatures~\cite{zhang2021temperature} or individualized temperatures for each training example~\cite{qiu2023not}. ProbInfoNCE uses an additive query--reference temperature for each pair, with a comparison to the method of \citet{zhang2021temperature} in Appendix~\ref{appendix:ablate}.

\section{Method}

\subsection{Preliminary: InfoNCE}

Following Sample4Geo~\cite{deuser2023sample4geo}, many recent CVGL works~\cite{panorama-bev,mi2024congeo,xia2025cross,zhang2026geo,zhang2025vici} adopt InfoNCE loss for training. In this section, we first introduce the definition of the commonly used InfoNCE loss for CVGL. Let $\tilde f$ be the shared pre-normalization encoder, instantiated as ConvNeXt-B~\cite{liu2022convnet} in Fig.~\ref{fig:teaser}, and define the final retrieval embedding map by
\begin{equation}
    f(x)=\frac{\tilde f(x)}{\lVert \tilde f(x)\rVert_2},
    \label{eq:l2_normalization}
\end{equation}
Let $q_i=f(x_i^q)$ and $r_i=f(x_i^r)$ denote the $\ell_2$-normalized query and reference features extracted by the shared encoder. Standard symmetric InfoNCE~\cite{oord2018representation,radford2021learning} is
\begin{align}
    \mathcal{L}_{\mathrm{InfoNCE}}
    &=
    \frac{1}{2N}\sum_{i=1}^N
    \left(
    -\log
    \frac{\exp(q_i^\top r_i / \tau)}{\sum_{j=1}^N \exp(q_i^\top r_j / \tau)}
    -\log
    \frac{\exp(r_i^\top q_i / \tau)}{\sum_{j=1}^N \exp(r_i^\top q_j / \tau)}
    \right).
    \label{eq:infonce}
\end{align}

\subsection{Probabilistic motivation}
\label{sec:setup}

We use $x = \Phi(z,v,a,\xi)$ to motivate sample-adaptive contrastive learning and appearance augmentation. We first characterize variation in query and reference observations.

Let $Z$ denote the geographic location variable shared by a positive query--reference pair. Given a specific location $Z=z$, the query observation and the reference observation are generated by two branch-specific sensing processes:
\begin{equation}
    X^q = \Phi_q(z, N^q),
    \qquad
    X^r = \Phi_r(z, N^r),
    \label{eq:cvgl_generation}
\end{equation}
where $q,r$ denote query and reference, and $N^q=(V^q,A^q,\Xi^q)$ and $N^r=(V^r,A^r,\Xi^r)$ collect nuisance factors in the query and reference branches, respectively. Here $V$ denotes structural viewpoint, $A$ denotes appearance factors such as illumination and weather, and $\Xi$ denotes residual domain-specific factors, such as sensor artifacts. Thus, a positive pair shares the same retrieval variable $z$ but may differ substantially in viewpoint, appearance, and sensor.

Let $Y^q=f(X^q),Y^r=f(X^r)$ be the normalized embeddings. Ideally, all observations from the same location should collapse to a common location prototype:
\begin{equation}
    f\!\left(\Phi_q(z,N^q)\right) \approx \psi(z),
    \qquad
    f\!\left(\Phi_r(z,N^r)\right) \approx \psi(z),
    \label{eq:prototype_goal}
\end{equation}
while prototypes of different locations should remain separated.

To characterize embedding variation, define the conditional mean and covariance of query and reference branches:
\begin{equation}
\begin{aligned}
    \mu_q(z)&=\mathbb{E}[Y^q\mid Z=z],
    &\qquad
    \mu_r(z)&=\mathbb{E}[Y^r\mid Z=z],\\
    \Sigma_q(z)&=\operatorname{Var}(Y^q\mid Z=z),
    &\qquad
    \Sigma_r(z)&=\operatorname{Var}(Y^r\mid Z=z).
\end{aligned}
\label{eq:conditional_moments}
\end{equation}

Assuming $N^q \perp N^r \mid Z=z$, we obtain the following bias--variance decomposition:
\begin{equation}
    \mathbb{E}\!\left[\lVert Y^q-Y^r\rVert_2^2 \mid Z=z\right]
    =
    \underbrace{\operatorname{tr}\!\left(\Sigma_q(z)\right)}_{\text{query-side variation}}
    +
    \underbrace{\operatorname{tr}\!\left(\Sigma_r(z)\right)}_{\text{reference-side variation}}
    +
    \underbrace{\lVert \mu_q(z)-\mu_r(z)\rVert_2^2}_{\text{cross-view mismatch}} .
    \label{eq:robustness_decomp}
\end{equation}

This decomposition concerns positive-pair embedding distance, while retrieval also depends on separation from negative references. From this perspective, the shared temperature $\tau$ in Eq.~\eqref{eq:infonce} does not explicitly account for sample-dependent uncertainty, although contrastive training can affect all three terms in Eq.~\eqref{eq:robustness_decomp}. Hard negative mining in Sample4Geo~\cite{deuser2023sample4geo} encourages separation from confusable references, while PanoBEV~\cite{panorama-bev} and Geo$^2$~\cite{zhang2026geo} address viewpoint variation through geometric or viewpoint-based image transformations. \uline{However, appearance-induced query variation remains underexplored in CVGL.} This perspective motivates two complementary choices: adapting contrastive scaling to individual samples and providing query images with appearance variation.

For the loss design, consider independent Gaussian perturbations around the deterministic unit-norm features:
\begin{align}
    s_i^q &= q_i + \epsilon_i^q,
    \qquad
    \epsilon_i^q \sim \mathcal{N}(0,\Sigma_i^q),\\
    s_j^r &= r_j + \epsilon_j^r,
    \qquad
    \epsilon_j^r \sim \mathcal{N}(0,\Sigma_j^r),
    \label{eq:mean_covariance}
\end{align}
where $q_i=f(x_i^q)$, $r_j=f(x_j^r)$, $q_i,r_j,s_i^q,s_j^r\in\mathbb{R}^{d}$, and $d$ denotes the embedding dimension. The positive semidefinite covariance matrices $\Sigma_i^q,\Sigma_j^r\in\mathbb{R}^{d\times d}$ and auxiliary variables $s_i^q,s_j^r$ describe perturbations for analysis only. The loss uses deterministic embeddings and learned scalar scores.

Because independent Gaussian noises add under subtraction, we have
\begin{equation}
    s_i^q-s_j^r
    \sim
    \mathcal{N}\!\left(q_i-r_j,\,\Sigma_i^q+\Sigma_j^r\right),
    \label{eq:difference_distribution}
\end{equation}
which, under the independence assumption, implies
\begin{equation}
    \mathbb{E}\!\left[\lVert s_i^q-s_j^r\rVert_2^2\right]
    =
    \lVert q_i-r_j\rVert_2^2
    +
    \operatorname{tr}\!\left(\Sigma_i^q\right)
    +
    \operatorname{tr}\!\left(\Sigma_j^r\right).
    \label{eq:expected_distance}\end{equation}

Eq.~\eqref{eq:expected_distance} has the same second-moment form as Eq.~\eqref{eq:robustness_decomp} (see Appendix~\ref{appendix:proof}): the query- and reference-side covariance traces add to the deterministic squared distance. Since $q_i$ and $r_j$ are unit norm, $\lVert q_i-r_j\rVert_2^2=2-2q_i^\top r_j$. We preserve the additive uncertainty structure in ProbInfoNCE with two nonnegative, feature-dependent learned surrogates whose sum defines a pairwise scale. The learned scales are optimized for retrieval and do not directly estimate the covariance traces.

\begin{table}[t]
\vspace{-5mm}
\centering
\caption{Comparison with existing datasets.}
\resizebox{0.95\textwidth}{!}{
\begin{tabular}{lcccccc}
\hline
 & CVUSA~\cite{Zhai_2017_CVPR} & CVACT~\cite{CVACT} & VIGOR~\cite{zhu2021vigor} & CVGlobal~\cite{panorama-bev} & DRESS~\cite{xia2025cross} & CAV-Geo \\
\hline
Query locations   & 44,416 & 128,334 & 105,214 & 134,233 & 174,934 & 255,875\\
Query images   & 44,416 & 128,334 & 105,214 & 134,233 & 174,934 & 511,750\\
Satellite images & 44,416 & 128,334 & 90,618 & 134,233 & 422,760 & 439,846\\
Global & \ding{53}& \ding{53}& \ding{53}& \ding{51}& \ding{51}& \ding{51}\\
Regions &Suburban&Urban&Urban&Urban&Urban + Suburban&Urban + Suburban\\
Weather &Sunny&Sunny&Sunny&Sunny&Sunny&Sunny + Rainy + Snowy + Foggy \\
Daylight &daytime &daytime &daytime &daytime &daytime &daytime + night \\

\hline
\end{tabular}
}
\vspace{-3mm}
\label{tab:dataset}
\end{table}

\begin{figure}
\centering
\captionsetup{skip=4pt}
\includegraphics[width=0.95\textwidth]{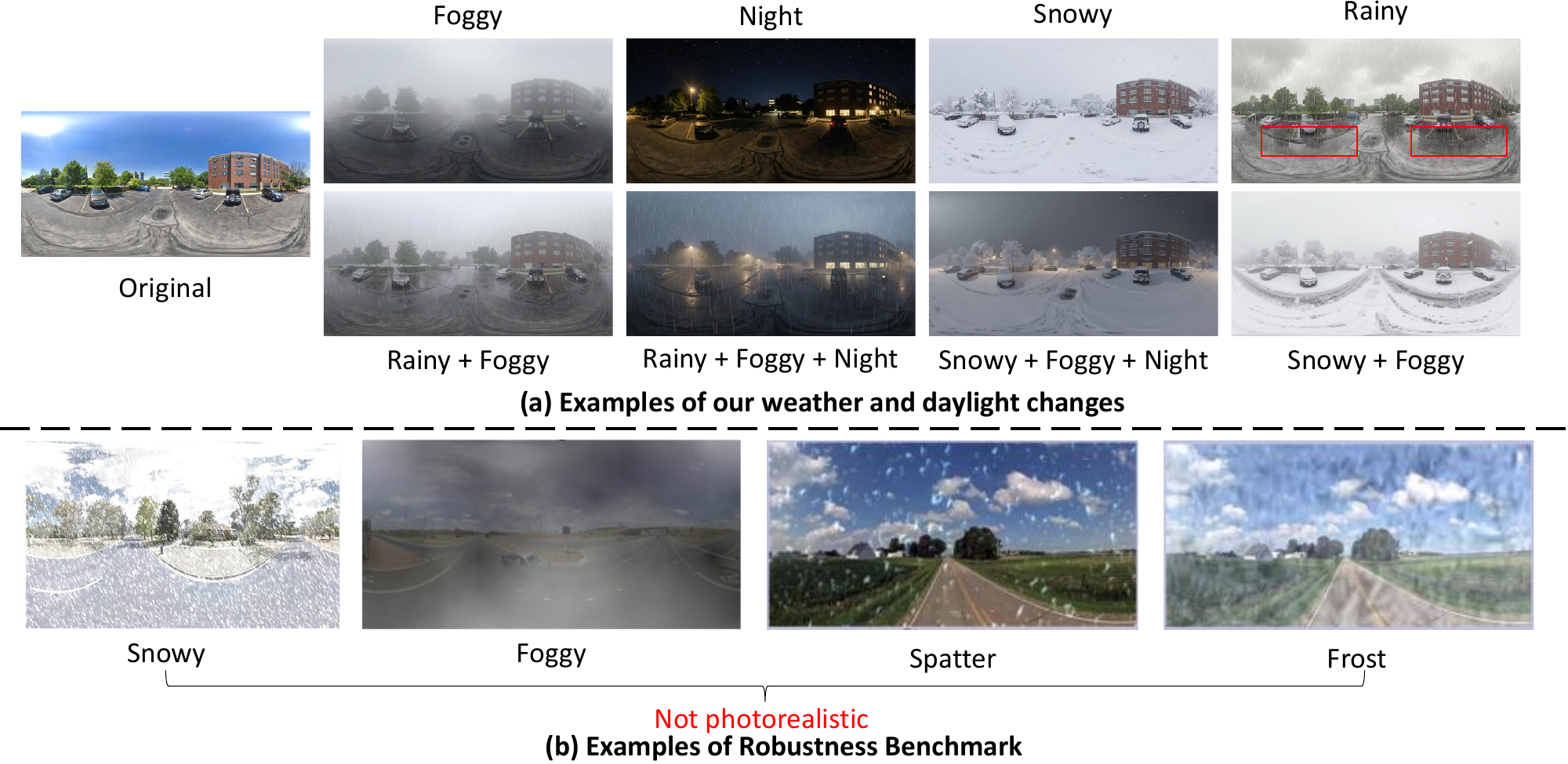}
\captionof{figure}{(a) Visualization of our weather and daylight changes. The images are photorealistic and preserve scene layouts. \textcolor{red}{Red} boxes show the reflection generated in the rainy case. (b) Examples from robustness benchmark~\cite{zhang2024benchmarking}. We use existing examples from this benchmark for the comparison.\vspace{-6mm}
}
\label{fig:dataset}
\end{figure}

\subsection{ProbInfoNCE: uncertainty-aware contrastive learning}\label{sec:probinfonce}

The additive scale leads to the contrastive logit $q_i^\top r_j/\tau_{ij}$ under the isotropic Gaussian likelihood ratio against a zero-similarity reference (Appendix~\ref{appendix:derivation}). A lightweight softplus MLP predicts its nonnegative query and reference components, whose sum replaces the shared temperature in Eq.~\eqref{eq:infonce}:
\begin{equation}
    \tau_{ij}
    =
    \sigma_\theta(q_i)
    +
    \sigma_\theta(r_j)
    +
    \varepsilon,
    \qquad
    \varepsilon>0,
    \label{eq:pair_temp}
\end{equation}
where $\sigma_\theta(\cdot)\ge 0$ predicts a scalar uncertainty score. For brevity, $\sigma_\theta(q_i)$ and $\sigma_\theta(r_j)$ denote scores computed from the corresponding pre-normalization features $\tilde f(x_i^q)$ and $\tilde f(x_j^r)$. We define the ProbInfoNCE losses as
\begin{equation}
    \ell_i^{q\rightarrow r}
    =
    -\log
    \frac{\exp(q_i^\top r_i / \tau_{ii})}
    {\sum_{j=1}^N \exp(q_i^\top r_j / \tau_{ij})},
    \qquad
    \ell_i^{r\rightarrow q}
    =
    -\log
    \frac{\exp(r_i^\top q_i / \tau_{ii})}
    {\sum_{j=1}^N \exp(r_i^\top q_j / \tau_{ji})}.
    \label{eq:prob_infonce_k}
\end{equation}
Here the reverse direction uses $\tau_{ji}$ because the candidate pair is $(q_j,r_i)$. The final objective is
\begin{equation}
    \mathcal{L}_{\mathrm{ProbInfoNCE}}(q,r)
    =
    \frac{1}{2N}\sum_{i=1}^N
    \left(
    \ell_i^{q\rightarrow r}
    +
    \ell_i^{r\rightarrow q}
    \right)
    +
    \frac{\lambda}{2N}
    \sum_{i=1}^N
    \left[
    \sigma_\theta(q_i)
    +
    \sigma_\theta(r_i)
    \right].
    \label{eq:prob_infonce}
\end{equation}

$\sigma_\theta(q)$ and $\sigma_\theta(r)$ are learned jointly with the encoder as effective uncertainty scales for the contrastive logits. They do not directly estimate the conditional covariance terms in Eq.~\eqref{eq:robustness_decomp}. The learned scales need not increase with appearance degradation (see Appendix~\ref{appendix:sigma}). The regularizer in Eq.~\eqref{eq:prob_infonce} penalizes large scores. At inference, we rank reference candidates by $q_i^\top r_j/\tau_{ij}$, retaining the uncertainty predictor.


\subsection{Training with appearance augmentation}
We use appearance augmentation to provide same-location query variants under different weather and daylight conditions. Let $q_a$ denote a batch of appearance-augmented queries, $q_o$ their original counterparts, and $r$ the reference batch. Matching indices correspond to the same geolocation. We consider the following training strategies (visualized in Fig.~\ref{fig:strategy}):
\begin{itemize}[leftmargin=*]
    \item \textbf{MixBatch.} Construct $q$ by randomly partitioning indices $1,2,...,B$, where $B$ is batch size, into two disjoint sets $I$ and $J$ with $|I| = |J|$. Then set $q[I] = q_a[I]$ and $q[J] = q_o[J]$ (in torch-like notation). Compute the loss as $\mathcal{L}_{Mix} = \mathcal{L}_{ProbInfoNCE}(q,r)$.

    \item \textbf{Dual matrix.} Compute $\mathcal{L}_{Dual} = \lambda_1\mathcal{L}_{ProbInfoNCE}(q_o,r) + \lambda_2\mathcal{L}_{ProbInfoNCE}(q_a,r)$.
    
    \item \textbf{Query-to-query (q2q) alignment.}  $\mathcal{L}_{q2q}=\mathcal{L}_{ProbInfoNCE}(q_o,q_a)$.
\end{itemize}

Here, ProbInfoNCE adapts contrastive scaling to individual samples, while appearance augmentation provides supervision for appearance-induced variation in the query branch. MixBatch and Dual matrix encourage robustness to query-side variation by feeding additional training data to the model. Query-to-query (q2q) alignment directly encourages consistency between original and appearance-augmented query embeddings. We find that the dual matrix strategy with query-to-query alignment achieves the best performance, which supports the effectiveness of training for robustness to query-side variation. Therefore, our final training loss is:
\begin{align}
\label{eq:final_loss}
    \mathcal{L} = \mathcal{L}_{Dual}+ \lambda_3\mathcal{L}_{q2q}.
\end{align}

\section{Dataset Curation}

\begin{wraptable}{r}{0.62\textwidth}
\vspace{-13mm}
\captionsetup{skip=2pt}
\centering
\tiny
\caption{Quantitative results on VIGOR. Each block reports recall at top-K (R@K) and Hit Rate. $^{\dagger}$ indicates Polar Transformation is applied. * means our reproduction. We mark PanoBEV and Geo$^2$ with \textcolor{gray!90}{gray} and \uline{exclude them from ranking} as they require additional inputs and models. The best results are \textbf{boldfaced} and the second-best results are \uline{underlined}.}
\setlength{\tabcolsep}{1.2pt}
\resizebox{\linewidth}{!}{
\begin{tabular}{l|ccccc|ccccc}
\toprule
\multirow{2}{*}{Method} &
\multicolumn{5}{c|}{VIGOR Same} &
\multicolumn{5}{c}{VIGOR Cross} \\
\cmidrule(lr){2-6}
\cmidrule(lr){7-11}
& R@1 & R@5 & R@10 & R@1\% & Hit Rate
& R@1 & R@5 & R@10 & R@1\% & Hit Rate \\
\midrule
SAFA$^{\dagger}$~\cite{SAFA}
& 33.93 & 58.42 & 68.12 & 98.24 & 36.87
& 8.20 & 19.59 & 26.36 & 77.61 & 8.85 \\

TransGeo~\cite{transgeo}
& 61.48 & 87.54 & 91.88 & 99.56 & 73.09
& 18.99 & 38.24 & 46.91 & 88.94 & 21.21 \\

SAIG-D~\cite{SAIG}
& 65.23 & 88.08 & - & \uline{99.68} & 74.11
& 33.05 & 55.94 & - & 94.64 & 36.71 \\

GeoDTR~\cite{GeoDTR}
& 56.51 & 80.37 & 86.21 & 99.25 & 61.76
& 30.02 & 52.67 & 61.45 & 94.40 & 30.19 \\

GeoDTR+~\cite{geodtr+}
& 59.01 & 81.77 & 87.10 & 99.07 & 67.41
& 36.01 & 59.06 & 67.22 & 94.95 & 39.40 \\

Sample4Geo~\cite{deuser2023sample4geo}
& \uline{77.86} & \uline{95.66} & \uline{97.21} & 99.61 & \uline{89.82}
& \uline{61.70} & \uline{83.50} & \uline{88.00} & \uline{98.17} & \uline{69.87} \\

\rowcolor{gray!50}
PanoBEV$^*$~\cite{panorama-bev}
& 80.07 & 96.84 & 98.03 & 99.77 & 91.98
& 67.20 & 87.31 & 90.77 & 98.51 & 76.39 \\

\rowcolor{gray!50}
Geo$^2$~\cite{zhang2026geo}
& 81.59 & 96.53 & 98.62 & 99.68 & 90.35
& 66.71 & 87.34 & 91.02 & 98.25 & 72.13 \\

\midrule
Ours
& \textbf{81.92} & \textbf{97.46} & \textbf{98.35} & \textbf{99.72} & \textbf{94.13}
& \textbf{70.10} & \textbf{89.60} & \textbf{92.39} & \textbf{98.55} & \textbf{79.73} \\
\bottomrule
\end{tabular}
}
\vspace{-3mm}
\label{tab:vigor}
\end{wraptable}

\paragraph{Raw Data Curation:} To curate CAV-Geo, we first combine DRESS~\cite{xia2025cross} and VIGOR~\cite{zhu2021vigor}. We chose DRESS for its large scale and coverage of both urban and suburban areas. VIGOR is chosen because it is one of the most popular benchmarks. By doing so, in addition to our dataset, we also provide appearance variation data for VIGOR. Among the cities in VIGOR (Chicago, New York, Seattle, and San Francisco), only Chicago is also included in DRESS. We retain the VIGOR version of Chicago because its satellite images have higher resolution ($640\times640$ in VIGOR, $224\times224$ in DRESS). In addition to resolution, VIGOR collects all images from Google Maps, but DRESS collects street-view images from Google Maps and satellite images from Esri World Imagery. To unify them, we re-collect the satellite images in DRESS (excluding Chicago) via Google Maps Static API based on the provided GPS, following the satellite-image collection process of VIGOR~\cite{zhu2021vigor}. The comparison of our dataset with existing datasets is shown in Tab.~\ref{tab:dataset}.

\paragraph{Appearance Variation:} Notably, collecting a dataset under different weather and daylight conditions is extremely challenging, as these conditions cannot be directly controlled during real-world data collection. To obtain diverse query images under such conditions, we therefore employ FLUX.2 [klein] 9B~\cite{flux2klein2026} to edit the query to include one or more of rainy, snowy, foggy, and night conditions (details in \textcolor{blue}{Appendix}~\ref{appendix:edit}). We select this model for its strong editing quality, publicly available weights, and efficient distilled inference, balancing image quality and computational cost at the scale of CAV-Geo. To identify potential failure cases that may change geolocation cues after editing, we visually inspect 100 examples each with the lowest SIFT~\cite{lowe2004distinctive} Inlier ratio with RANSAC~\cite{fischler1981random}, CLIP similarity~\cite{radford2021learning}, and DINOv3 similarity~\cite{simeoni2025dinov3}. Among the inspected examples, we observed no changes to major geolocation cues, such as road layout or building structure. We provide visualizations in Fig.~\ref{fig:dataset} and the similarity values with corresponding visualization in \textcolor{blue}{Appendix}~\ref{appendix:simialrity} as evidence. In Fig.~\ref{fig:dataset} (a), the structures of the buildings and road are preserved, and the generation model can generate realistic reflections in the rainy case. The pattern-based corruption shown in Fig.~\ref{fig:dataset} (b), proposed by \citet{zhang2024benchmarking}, is not photorealistic. Note that we do not include appearance variation for the reference set because the reference set is supposed to be a \textbf{fixed offline database} with good quality, whereas the query is an online input.

\textbf{Evaluation Protocols}: Following prior work~\cite{zhu2021vigor,xia2025cross,panorama-bev}, we define two evaluation protocols, \textbf{Same-Area} and \textbf{Cross-Continent}. Under the Same-Area setting, all query locations from all cities are randomly split into a training and testing set, resulting in 128,056 training query locations and 127,819 testing query locations. To benchmark the model in an extreme scenario, we establish a challenging Cross-Continent protocol. We choose to train on cities outside North America (Johannesburg, London, Rio De Janeiro, Sydney, Taipei, and Tokyo) while testing in North American cities (Chicago, New York, San Francisco, Seattle, and Vancouver), totaling 129,094 training query locations and 126,781 testing query locations. Both partitions use satellite images acquired from Google Maps under the VIGOR collection protocol described above. More details can be found in \textcolor{blue}{Appendix}~\ref{appendix:dataset}.

\section{Experiments}
\label{sec:exp}

\begin{table*}[t]
\vspace{-5mm}
\captionsetup{skip=2pt}
\centering
\tiny
\caption{Quantitative results on CVUSA, CVACT Val, and CVACT Test in recall at top-K retrievals (R@K). $^{\dagger}$ indicates Polar Transformation is applied. * indicates we reproduce the results based on its codebase. We mark PanoBEV and Geo$^2$ with \textcolor{gray!90}{gray} and \uline{exclude them from ranking} as they require additional inputs and models. The best results are \textbf{boldfaced} and the second-best results are \uline{underlined}.}
\setlength{\tabcolsep}{3.2pt}
\resizebox{0.9\textwidth}{!}{
\begin{tabular}{l|cccc|cccc|cccc}
\toprule
\multirow{2}{*}{Method} &
\multicolumn{4}{c|}{CVUSA} &
\multicolumn{4}{c|}{CVACT Val} &
\multicolumn{4}{c}{CVACT Test} \\
\cmidrule(lr){2-5}
\cmidrule(lr){6-9}
\cmidrule(lr){10-13}
& R@1 & R@5 & R@10 & R@1\%
& R@1 & R@5 & R@10 & R@1\%
& R@1 & R@5 & R@10 & R@1\% \\
\midrule
SAFA$^{\dagger}$~\cite{SAFA}
& 89.84 & 96.93 & 98.14 & 99.64
& 81.03 & 92.80 & 94.84 & -
& - & - & - & - \\

TransGeo~\cite{transgeo}
& 94.08 & 98.36 & 99.04 & 99.77
& 84.95 & 94.14 & 95.78 & 98.37
& - & - & - & - \\

GeoDTR~\cite{GeoDTR}
& 93.76 & 98.47 & 99.22 & 99.85
& 85.43 & 94.81 & 96.11 & 98.26
& 62.96 & 87.35 & 90.70 & 98.61 \\

GeoDTR+~\cite{geodtr+}
& 95.05 & 98.42 & 98.92 & 99.77
& 87.76 & 95.50 & 96.50 & 98.32
& 67.75 & 90.15 & 92.73 & 98.53 \\

SAIG-D$^{\dagger}$~\cite{SAIG}
& 96.34 & 99.10 & 99.50 & 99.86
& 89.06 & 96.11 & 97.08 & \uline{98.89}
& 67.49 & 89.39 & 92.30 & 96.80 \\

Sample4Geo~\cite{deuser2023sample4geo}
& \uline{98.68} & \uline{99.68} & \uline{99.78} & \uline{99.87}
& \uline{90.35} & \uline{96.61} & \uline{97.53} & 98.78
& \uline{71.51} & \uline{92.42} & \uline{94.45} & \uline{98.70} \\

\rowcolor{gray!50}
PanoBEV$^*$~\cite{panorama-bev}
& 98.71 & 99.63 & 99.79 & 99.88
& 89.49 & 96.12 & 96.96 & 98.73
& 72.30 & 92.78 & 94.73 & 98.86 \\

\rowcolor{gray!50}
Geo$^2$~\cite{zhang2026geo}
& 98.83 & 99.72 & 99.79 & 99.91
& 94.36 & 97.41 & 97.97 & 99.05
& 75.08 & 94.89 & 95.77 & 99.01 \\

\midrule
Ours
& \textbf{99.24} & \textbf{99.76} & \textbf{99.83} & \textbf{99.90}
& \textbf{92.56} & \textbf{97.47} & \textbf{98.10} & \textbf{98.93}
& \textbf{74.06}  & \textbf{94.18} & \textbf{95.79}  & \textbf{98.95} \\
\bottomrule
\end{tabular}
}
\vspace{-5mm}
\label{tab:cvusa_cvact_main}
\end{table*}

\begin{wraptable}{r}{0.57\textwidth}
\vspace{-14mm}
\captionsetup{skip=2pt}
\centering
\tiny
\caption{Cross-dataset results in R@K. CVUSA$\rightarrow$CVACT means training on CVUSA and evaluating on CVACT, and similarly for CVACT$\rightarrow$CVUSA. $^{\dagger}$ indicates Polar Transformation is applied. * means our reproduction. We mark PanoBEV and Geo$^2$ with \textcolor{gray!90}{gray} and \uline{exclude them from ranking} as they require additional inputs and models. The best results are \textbf{boldfaced} and the second-best results are \uline{underlined}.}
\setlength{\tabcolsep}{2.2pt}
\resizebox{\linewidth}{!}{
\begin{tabular}{l|cccc|cccc}
\toprule
\multirow{2}{*}{Method} &
\multicolumn{4}{c|}{CVUSA$\rightarrow$CVACT} &
\multicolumn{4}{c}{CVACT$\rightarrow$CVUSA} \\
\cmidrule(lr){2-5}
\cmidrule(lr){6-9}
& R@1 & R@5 & R@10 & R@1\%
& R@1 & R@5 & R@10 & R@1\% \\
\midrule
SAFA$^{\dagger}$~\cite{SAFA}
& 30.40 & 52.93 & 62.29 & 85.82
& 21.45 & 36.55 & 43.79 & 69.83 \\

TransGeo~\cite{transgeo}
& 37.81 & 61.57 & 69.86 & 89.14
& 17.45 & 32.49 & 40.48 & 69.14 \\

GeoDTR~\cite{GeoDTR}
& 43.72 & 66.99 & 74.61 & 91.83
& 29.85 & 49.25 & 57.11 & 82.47 \\

GeoDTR+~\cite{geodtr+}
& \uline{60.16} & \uline{79.97} & 84.67 & 94.48
& \uline{52.56} & \uline{73.08} & \uline{79.82} & \uline{94.80} \\

SAIG-D$^{\dagger}$~\cite{SAIG}
& 15.29 & 33.07 & 42.14 & 72.95
& 18.97 & 35.60 & 44.28 & 75.33 \\

Sample4Geo~\cite{deuser2023sample4geo}
& 56.62 & 77.79 & \uline{87.02} & \uline{94.69}
& 44.95 & 64.36 & 72.10 & 90.65 \\

\rowcolor{gray!50}
PanoBEV$^*$~\cite{panorama-bev}
& 65.79 & 86.17 & 90.33 & 96.70
& 29.30 & 50.61 & 59.99 & 86.70 \\

\rowcolor{gray!50}
Geo$^2$~\cite{zhang2026geo}
& 63.17 & 82.53 & 87.88 & 95.09
& 55.14 & 73.58 & 80.03 & 95.33 \\

\midrule
Ours
& \textbf{65.65} & \textbf{86.36} & \textbf{90.27} & \textbf{96.89}
& \textbf{55.72} & \textbf{76.07} & \textbf{82.82} & \textbf{96.23} \\
\bottomrule
\end{tabular}
}
\vspace{-4mm}
\label{tab:cvusa_cvact_cross}
\end{wraptable}

 \paragraph{Datasets, baselines, and evaluation metrics.} We follow the most recent work~\cite{zhang2026geo} to report the evaluation results on three existing datasets: CVUSA~\citep{workman2015wide,Zhai_2017_CVPR}, CVACT~\citep{CVACT}, and VIGOR~\citep{zhu2021vigor}, as well as our own CAV-Geo dataset. Details of the dataset can be found in Tab.~\ref{tab:dataset}. SAFA~\cite{SAFA}, TransGeo~\cite{transgeo}, GeoDTR~\cite{GeoDTR}, SAIG~\cite{SAIG}, Sample4Geo~\cite{deuser2023sample4geo}, PanoBEV~\cite{panorama-bev}, and Geo$^2$~\cite{zhang2026geo} are selected as our baselines. We report recall accuracy at K (R@K, K = 1,5,10, and 1\%) for all datasets and hit rate for VIGOR and our dataset. R@K checks whether the designated ground-truth satellite image is among the top K. For both VIGOR and CAV-Geo, Hit Rate is the percentage of queries for which no negative tile scores higher than the main ground-truth tile, with the three semi-positive tiles ignored.

\paragraph{Training protocol.} We follow the training protocol of Sample4Geo to train our models. However, we initialize ConvNeXt-B~\cite{liu2022convnet} with weights distilled from DINOv3~\cite{simeoni2025dinov3} and replace InfoNCE with ProbInfoNCE. Our ablation study in Section~\ref{sec:ablation} shows that the performance is not solely due to DINOv3. We set $\lambda_1$, $\lambda_2$ in dual matrix to be 0.5, 0.5, and $\lambda_3$ in q2q to be 0.1 for our loss function shown in Eq.~\eqref{eq:final_loss}, and $\lambda$ to 0.5 in Eq.~\eqref{eq:prob_infonce}. For CVUSA and CVACT, we use ProbInfoNCE on original queries, without FLUX-generated variants or q2q alignment. More details are provided in \textcolor{blue}{Appendix}~\ref{appendix:training}.

\subsection{Experimental results}

\textbf{Fair comparison.} Since PanoBEV is partially open-sourced, we reproduce the results based on its codebase (details in \textcolor{blue}{Appendix}~\ref{appendix:reproduce}). It is important to note that PanoBEV~\cite{panorama-bev} and Geo$^2$~\cite{zhang2026geo} \uline{require substantially more GFLOPs and model parameters and can be implemented in parallel with any existing methods}. To ensure a fair comparison, we exclude PanoBEV and Geo$^2$ from direct ranking in standard benchmarks \uline{but keep them in the table for reference}. \textbf{We additionally plug PanoBEV into our method for a comparison under the same setting} in Sec.~\ref{sec:ablation}. As Geo$^2$ requires distributed training on at least four A100/H100 GPUs, we are unable to reproduce it with our resources.

\begin{table}[t]
\captionsetup{skip=2pt}
\centering
\tiny
\caption{Initial reference results on CAV-Geo. Appearance variation uses FLUX-edited queries with synthetic weather and daylight changes. Baselines are trained on ideal clear-weather daytime queries, while our Dual+q2q model uses appearance augmentation (Appendix~\ref{appendix:training}). $^*$ denotes our reproduction. The best results are \textbf{boldfaced}, excluding PanoBEV (gray) because it uses additional inputs and models.}
\label{tab:cvgac}
\setlength{\tabcolsep}{1.5pt}
\resizebox{\linewidth}{!}{
\begin{tabular}{l|ccccc|ccccc|ccccc|ccccc}
\toprule
\multirow{3}{*}{Method} & \multicolumn{10}{c|}{Original queries} & \multicolumn{10}{c}{Appearance variation} \\
\cmidrule(lr){2-11}\cmidrule(lr){12-21}
& \multicolumn{5}{c|}{Same Area} & \multicolumn{5}{c|}{Cross-Continent}
& \multicolumn{5}{c|}{Same Area} & \multicolumn{5}{c}{Cross-Continent} \\
\cmidrule(lr){2-6}\cmidrule(lr){7-11}\cmidrule(lr){12-16}\cmidrule(lr){17-21}
& R@1 & R@5 & R@10 & R@1\% & Hit
& R@1 & R@5 & R@10 & R@1\% & Hit
& R@1 & R@5 & R@10 & R@1\% & Hit
& R@1 & R@5 & R@10 & R@1\% & Hit \\
\midrule
GeoDTR~\cite{GeoDTR} & 9.50 & 25.99 & 35.76 & 98.33 & 10.73 & 3.21 & 13.19 & 20.09 & 56.69 & 3.78 & 0.75 & 2.95 & 5.12 & 32.73 & 0.81 & 0.28 & 1.36 & 2.47 & 12.58 & 0.32 \\
SAIG-S~\cite{SAIG} & 8.51 & 22.51 & 31.28 & 96.97 & 9.13 & 1.10 & 4.37 & 7.77 & 25.33 & 1.21 & 0.61 & 2.72 & 4.54 & 28.45 & 0.66 & 0.06 & 0.36 & 0.66 & 4.63 & 0.07 \\
SAIG-D~\cite{SAIG} & 11.40 & 26.31 & 36.31 & 97.46 & 12.94 & 4.61 & 15.30 & 20.20 & 59.89 & 4.93 & 0.63 & 2.68 & 4.09 & 27.00 & 0.67 & 0.24 & 1.76 & 2.43 & 12.76 & 0.29 \\
Sample4Geo~\cite{deuser2023sample4geo} & 57.64 & 78.47 & 82.94 & 98.42 & 63.78 & 13.64 & 33.41 & 42.06 & 91.89 & 18.45 & 3.00 & 6.28 & 8.00 & 37.43 & 3.31 & 0.69 & 2.21 & 3.31 & 26.05 & 0.91 \\
\rowcolor{gray!50}
PanoBEV$^*$~\cite{panorama-bev} & 61.79 & 81.91 & 85.95 & 98.95 & 68.11 & 18.50 & 41.77 & 50.53 & 93.37 & 25.91 & 3.62 & 7.63 & 9.75 & 48.61 & 3.94 & 0.91 & 3.04 & 4.50 & 37.87 & 1.25 \\
\midrule
Ours & \textbf{67.35} & \textbf{85.22} & \textbf{88.37} & \textbf{98.63} & \textbf{74.28} & \textbf{22.02} & \textbf{47.76} & \textbf{56.95} & \textbf{96.04} & \textbf{30.34} & \textbf{63.58} & \textbf{82.15} & \textbf{85.79} & \textbf{98.30} & \textbf{70.18} & \textbf{18.32} & \textbf{41.56} & \textbf{50.57} & \textbf{94.80} & \textbf{25.05} \\
\bottomrule
\end{tabular}
}
\end{table}

\begin{table*}[t]
\vspace{-1mm}
\centering
\small
\caption{Comparison across benchmarks, model size, and GFLOPs. We abbreviate Same to S, Cross to C, Val to V, Test to T, and remove `CV' from the data name, like CVUSA, to save space. GFLOPs is measured with a query ($384\times768$) - reference ($384\times384$) pair. GFLOPs of Geo$^2$ is estimated by simulating with VGGT and Sample4Geo. * means our reproduction.}
\vspace{-2mm}
\setlength{\tabcolsep}{3.5pt}
\resizebox{\textwidth}{!}{
\begin{tabular}{l|cc|cc|ccccc|cc}
\toprule
Methods 
& VIGOR S 
& VIGOR C 
& CAV-Geo S 
& CAV-Geo C 
& USA 
& ACT V 
& ACT T 
& USA$\rightarrow$ACT 
& ACT$\rightarrow$USA 
& \# Params 
& GFLOPs \\
\midrule
Sample4Geo~\cite{deuser2023sample4geo}
& 77.86 & 61.70 & 57.64 & 13.64 & 98.68 & 90.35 & 71.51 & 56.62 & 44.95 & 88.6M & 151.20 \\
PanoBEV$^*$~\cite{panorama-bev}
& 80.07 & 67.20 & 61.79 & 18.50 & 98.71 & 89.49 & 72.30 & \textbf{65.79} & 29.30 & $2\times$88.6M & 241.25 \\

Geo$^2$~\cite{zhang2026geo}
& 81.59 & 66.71 & - & - & 98.83 & \textbf{94.36} & \textbf{75.08} & 63.17 & 55.14 & 1.05B & $\approx$5000 \\

Ours
& \textbf{81.92}\ & \textbf{70.10} & \textbf{67.35} & \textbf{22.02} & \textbf{99.24} & 92.56 &  74.06 & 65.65 & \textbf{55.72} & 89.1M & 151.22 \\
\bottomrule
\end{tabular}
}
\label{tab:overall_summary}
\vspace{0mm}
\end{table*}

\begin{table}[t]
\captionsetup{skip=2pt}
\centering
\tiny
\caption{Ablation studies on loss, training strategy, and BEV transform. $\dagger$ means our reproduction with DINOv3 initialization.}
\setlength{\tabcolsep}{1.5pt}
\resizebox{0.9\linewidth}{!}{
\begin{tabular}{l|l|ccccc|ccccc}
\toprule
\multirow{2}{*}{Method} &
\multirow{2}{*}{Strategy} &
\multicolumn{5}{c|}{VIGOR Cross} &
\multicolumn{5}{c}{VIGOR Cross Appearance Change} \\
& & R@1 & R@5 & R@10 & R@1\% & Hit
& R@1 & R@5 & R@10 & R@1\% & Hit \\
\midrule
\multirow{4}{*}{InfoNCE$^\dagger$}
& Original \ding{172}& 64.74 & 86.18 & 90.00 & 98.50 & 73.74 & 12.21 & 22.68 & 27.19 & 56.47 & 13.82 \\
& MixBatch \ding{173} & 65.26 & 86.35 & 90.24 & 98.52 & 74.16 & 61.50 & 83.41 & 87.86 & 98.16 & 69.64 \\
& Dual matrix \ding{174} & \textbf{66.90} & \textbf{87.36} & \textbf{90.96} & \textbf{98.62} & \textbf{75.58} & \textbf{62.91} & \textbf{84.20} & \textbf{88.49} & \textbf{98.22} & \textbf{70.93} \\
& Dual matrix w/ q2q \ding{175} & 65.57 & 86.14 & 89.99 & 98.38 & 74.10 & 61.80 & 83.39 & 87.83 & 98.02 & 69.84 \\

\midrule
\multirow{4}{*}{ProbInfoNCE}
& Original \ding{176} & 68.07 & 88.72 & 91.89 & \textbf{98.71} & 75.64 & 13.82 & 24.44 & 28.83 & 55.19 & 15.45 \\
& MixBatch \ding{177}& 68.48 & 88.85 & 91.98 & 98.60 & 78.25 & 63.01 & 84.31 & 88.47 & 97.95 & 71.45 \\
& Dual matrix \ding{178} & 69.26 & 89.42 & 92.23 & 98.57 & 78.99 & 64.01 & 84.80 & 88.66 & 97.92 &72.35 \\
& Dual matrix w/ q2q \ding{179}& \textbf{70.10} & \textbf{89.60} & \textbf{92.39} & 98.55 & \textbf{79.73} & \textbf{66.69} & \textbf{87.05} & \textbf{90.58} & \textbf{98.17} & \textbf{75.83} \\
\midrule
\multirow{2}{*}{BEV transform}& PanoBEV$\dagger$~\cite{panorama-bev} \ding{180}& 68.77 & 88.39 & 91.30 & \textbf{98.81} & 77.95 &10.21&20.77&24.38&56.39&12.02 \\

 &Dual matrix w/ q2q \ding{181}& \textbf{73.12} & \textbf{91.19} & \textbf{93.69} & 98.76 & \textbf{82.63} & \textbf{68.09} & \textbf{87.83} & \textbf{91.24} & \textbf{98.34} & \textbf{77.03} \\

\bottomrule
\end{tabular}
}
\label{tab:vigor_appearance}
\vspace{0mm}
\end{table}

\textbf{Quantitative results on standard benchmarks.} Tables~\ref{tab:vigor}, \ref{tab:cvusa_cvact_main}, and~\ref{tab:cvusa_cvact_cross} report results on VIGOR, CVUSA, CVACT, and cross-dataset transfer. Under the ranking protocol above, our method achieves the highest R@1 across all settings. Relative to Sample4Geo~\cite{deuser2023sample4geo}, R@1 improves by $13.6\%$ on VIGOR cross-area and $24.0\%$ on CVACT$\rightarrow$CVUSA. Even compared with PanoBEV~\cite{panorama-bev} and Geo$^2$~\cite{zhang2026geo}, which require additional inputs and models, our method achieves higher R@1 on VIGOR, CVUSA, and CVACT$\rightarrow$CVUSA, while remaining competitive on CVACT and CVUSA$\rightarrow$CVACT. Together with the controlled ablations, these standard-benchmark results provide the primary evidence for our method's effectiveness.

\textbf{CAV-Geo: initial reference results.} For CAV-Geo, we report reproduced baselines alongside our results to establish initial references for future research (Tab.~\ref{tab:cvgac}). Our primary method comparisons use the established benchmarks above. The original-query results highlight the difficulty of the dataset even under ideal conditions. Sample4Geo achieves only 57.64 R@1 in the same-area setting, below its 61.70 on VIGOR cross-area. The cross-continental setting is especially challenging, with several existing methods achieving less than 10\% R@1. Our model reaches 67.35 R@1 on Same-Area and 22.02 on Cross-Continent, while the low absolute recall underscores the difficulty of cross-continental generalization.

\textbf{Appearance variation diagnostic.} The appearance variation results in Tab.~\ref{tab:cvgac} illustrate the difficulty that models trained under ideal clear-weather daytime conditions face when handling weather and daylight changes. On the same-area split, Sample4Geo drops from 57.64 R@1 on original queries to 3.00 on FLUX-edited queries. Our model, trained with appearance augmentation, achieves 63.58 R@1 on Same-Area and 18.32 on Cross-Continent for edited queries. Matched comparisons in Appendix~\ref{reb:cav_controls} examine the loss under the same appearance supervision. Appendix~\ref{reb:cities} reports the Cross-Continent results by held-out city.

\textbf{Qualitative visualization.} Fig.~\ref{fig:qual} compares retrievals on original and FLUX-edited queries. In the edited examples, Sample4Geo, trained only on clear-weather queries, misses the correct location. Some top-ranked candidates share the edited query's broad colors (white for snow or dark blue for night) despite different road layouts, illustrating its sensitivity to appearance changes. Additional examples are in \textcolor{blue}{Appendix}~\ref{appendix:qual}.

Overall, our method achieves state-of-the-art performance on most datasets and is competitive with, and in several cases outperforms, heavier models while requiring substantially less computation, as shown in Tab.~\ref{tab:overall_summary}. Our method adds negligible computational cost compared with Sample4Geo, while PanoBEV and Geo$^2$ require substantially more GFLOPs.

\subsection{Ablation study}
\label{sec:ablation}\setlength{\parskip}{6pt}

\textbf{Joint effect of the loss and appearance supervision.} Table~\ref{tab:vigor_appearance} compares the objectives and training strategies on VIGOR Cross-Area and tests compatibility with PanoBEV. Within each loss setting, the Original and MixBatch rows compare training with and without appearance augmentation under the same initialization, isolating its effect. Row \ding{172} uses Sample4Geo~\cite{deuser2023sample4geo} with the DINOv3 distilled backbone. We find:

\begin{itemize}[leftmargin=20pt,noitemsep,topsep=2pt]

\item \ding{172} versus \ding{179} shows that DINOv3 alone does not explain our improvement.

\item Across matched strategies, ProbInfoNCE yields 3.5--6.9\% relative R@1 gains over InfoNCE (rows \ding{172}--\ding{179}). Appendix~\ref{appendix:ablate} examines the scale structure, learning objective, and inference score.

\item \ding{173}--\ding{175} outperform \ding{172}, and \ding{177}--\ding{179} outperform \ding{176}, on the test split without appearance changes. Appearance augmentation thus also improves performance on original clear-weather queries, consistent with Eq.~\eqref{eq:robustness_decomp}.

\item Query-to-query (q2q) alignment raises Dual-matrix R@1 with ProbInfoNCE (\ding{178} vs. \ding{179}) and lowers it with InfoNCE (\ding{174} vs. \ding{175}). This pattern is consistent with adaptive scaling helping q2q alignment.

\item PanoBEV~\cite{panorama-bev} is compatible with our method (\ding{180} vs. \ding{181}). With the same initialization, our training protocol raises its R@1 by 6\% relative. \uline{The BEV transform is not our contribution}, so we report it only as an ablation.
\end{itemize}

\begin{figure}
  \vspace{3mm}
  \centering
  \includegraphics[width=\textwidth]{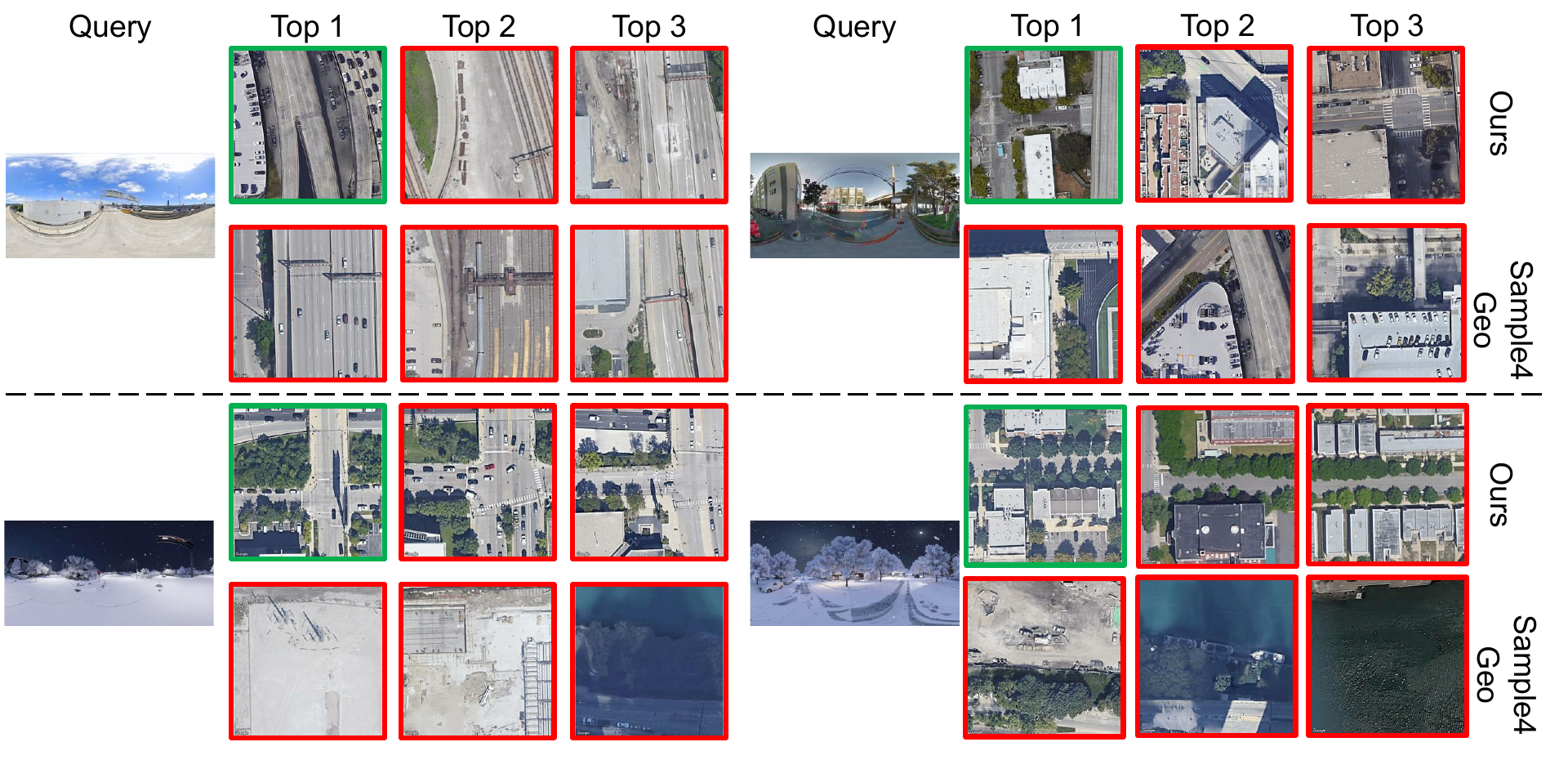}
  \vspace{-1mm}
  \caption{Qualitative Comparisons. Positives are in \textcolor{green}{green}, negatives are in \textcolor{red}{red}.}
  \vspace{3mm}
  \label{fig:qual}

\end{figure}

\section{Conclusion}

We motivate ProbInfoNCE through a probabilistic view of CVGL that distinguishes location-preserving content from viewpoint, appearance, and residual nuisance factors. ProbInfoNCE is an uncertainty-aware contrastive loss that adaptively accounts for sample-dependent ambiguity during training. We further introduce CAV-Geo, a large-scale global benchmark with explicit weather and daylight variation and a challenging cross-continental split. Experiments across standard and proposed benchmarks show that combining ProbInfoNCE with appearance augmentation improves robustness and generalization under both cross-view and appearance shifts.

\clearpage
\endgroup\subsection*{AI use statement}
We used FLUX to generate weather and daylight variations of street-view images for CAV-Geo, as described in Appendix~\ref{appendix:edit}. We also used GPT6-Astra as an image-pair evaluator of geolocation preservation, as reported in Appendix~\ref{appendix:simialrity}. The manuscript reports quantitative similarity checks and visual inspection of edited images, together with the limitations of these checks. We used GPT-6 to polish the writing and OpenAI Codex to assist with manuscript editing and LaTeX formatting. The authors take responsibility for the final content of this work, including text, claims, and artifacts produced with the aid of generative AI.

\subsection*{Ethics statement}
Cross-view geo-localization can aid localization, disaster response, and map updating, but can also expose private locations and enable surveillance, stalking, or unauthorized tracking. We discuss these risks in Appendix~\ref{appendx:broader}. CAV-Geo includes generatively edited street-view images. The checks for changes to geolocation cues and their limitations are described in Appendices~\ref{appendix:simialrity} and \ref{appendx:limitation}. The source-data terms and access arrangements are described in Appendix~\ref{appendix:dataset}.

\subsection*{Reproducibility statement}
Section~\ref{sec:exp} describes the experimental setup. Appendices~\ref{appendix:edit} and \ref{appendix:dataset} document image editing and dataset splits, and Appendix~\ref{appendix:training} specifies optimization, architecture, and hardware settings. Appendices~\ref{appendix:proof} and \ref{appendix:derivation} provide supporting derivations, and Appendix~\ref{appendix:reproduce} documents the PanoBEV reproduction.

{
\small
\bibliographystyle{geoloc_refs}
\bibliography{main}
}

\clearpage
\appendix

\begingroup
\raggedbottom
\captionsetup{font=small,labelfont=bf,skip=5pt}
\setlength{\textfloatsep}{12pt plus 2pt minus 2pt}
\setlength{\floatsep}{12pt plus 2pt minus 2pt}
\setlength{\intextsep}{10pt plus 2pt minus 2pt}
\makeatletter
\setlength{\@fptop}{0pt}
\setlength{\@fpsep}{14pt plus 2pt minus 2pt}
\makeatother

\FloatBarrier
\begin{center}
    {\Large \bfseries Appendix}
\end{center}
\vspace{0.5em}

The appendix is structured as follows:

\begin{itemize}[leftmargin=1.5em,itemsep=1pt,parsep=0pt,topsep=4pt]
    \item Section~\ref{appendix:ablate}: Additional ablation studies.
    \item Section~\ref{appendix:proof}: Proof of Eq.~\ref{eq:expected_distance}.
    \item Section~\ref{appendix:derivation}: Exact score equivalence and contrastive likelihood derivation.
    \item Section~\ref{appendix:edit}: Details on image editing.
    \item Section~\ref{appendix:simialrity}: Evidence to show strong similarity between original and edited queries.
    \item Section~\ref{appendix:dataset}: CAV-Geo dataset and city-level evaluation.
    \item Section~\ref{appendix:sigma}: Understanding the predicted uncertainty $\sigma$.
    \item Section~\ref{appendix:reproduce}: Details on reproducing PanoBEV~\cite{panorama-bev}.
    \item Section~\ref{appendix:training}: More details on the training setup.
    \item Section~\ref{appendix:qual}: Additional visual examples for our dataset and visual comparisons.
    \item Section~\ref{appendix:distribution}: No-change FLUX editing control.
    \item Section~\ref{appendx:limitation}: Limitations and future work.
    \item Section~\ref{appendx:broader}: Broader impact.
\end{itemize}

\FloatBarrier
\section{Additional Ablation Studies}
\label{appendix:ablate}
The expected-distance decomposition in Eq.~\eqref{eq:robustness_decomp} motivates two complementary ways to preserve location identity. ProbInfoNCE adjusts matching evidence using the scale of each observation. Location-preserving editing supplies appearance-varied queries, which Dual aligns to a shared satellite reference and q2q aligns to one another. The following experiments test the score structure and how the objective learns from this supervision.

Unless stated otherwise, retrieval results in this section are R@1 (\%), and VIGOR comparisons use the Cross-Area split with the same DINOv3-initialized ConvNeXt-B, original and FLUX-edited training queries, and Dual+q2q supervision. Cosine scoring uses the inner product of $L_2$-normalized embeddings. Native scoring uses Eq.~\eqref{eq:probinfo_score} with the two image scales from the shared softplus MLP and $\varepsilon=10^{-6}$. ProbInfoNCE uses native scoring unless otherwise specified. Recall differences are given in percentage points (pp).

\subsection{Scale parameterization and regularization}
\label{reb:parameterizations}
The independent isotropic perturbation model gives the exact additive logit in Eq.~\eqref{eq:likelihood_ratio}. We test this structure by holding the training framework fixed and varying how the scales enter the score. Query-only and reference-only controls use the same MLP architecture on retrieval features. Multiplication retains both image scales but changes their combination. The learned-bias control adds a learned pairwise bias to the similarity logit.

\begin{table}[!htbp]
\centering\small
\caption{Scale parameterizations on VIGOR Cross-Area. The query-only condition is the anchor-scaling control in Table~\ref{tab:add_ablate}.}
\label{tab:reb_parameterizations}
\begin{tabular}{lrr}
\toprule
Scale parameterization & Original & FLUX \\
\midrule
Query-only & 66.27 & 62.10 \\
Reference-only & 68.51 & 64.62 \\
Multiplicative & 68.67 & 65.07 \\
Learned pairwise similarity bias & 67.07 & 63.20 \\
Additive (ProbInfoNCE) & \textbf{70.10} & \textbf{66.69} \\
\bottomrule
\end{tabular}
\end{table}

\textbf{Among the tested parameterizations, only addition implements Eq.~\eqref{eq:likelihood_ratio} under the stated model, and it achieves the highest recall on both original and edited queries (Table~\ref{tab:reb_parameterizations}).} This agreement between the derived structure and the empirical ranking supports the probabilistically motivated additive design. Addition improves on query-only scaling by 3.83 pp on original queries and 4.59 pp on FLUX-edited queries. The multiplicative control tests the combination rule with both endpoints retained, while the reference-only and learned-bias controls test whether candidate information or a more flexible logit suffices in this setting. For fixed embeddings, a positive query-only scale preserves the candidate ranking because it rescales all scores for that query equally. It can nevertheless affect optimization and the learned embeddings. Appendix~\ref{reb:cross_editor} examines inference scoring with the checkpoint held fixed.

\paragraph{Scale regularization.}
Table~\ref{tab:add_ablate} reports the full retrieval metrics for the query-only temperature control adapted from \citet{zhang2021temperature}, along with an ablation of the scale penalty in Eq.~\eqref{eq:prob_infonce}. Removing the penalty lowers R@1 from 70.10 to 68.24 on original VIGOR Cross-Area queries.

\begin{table}[!hbp]

\centering
\tiny
\caption{Ablation study on the regularization term and temperature scaling.}
\setlength{\tabcolsep}{3.2pt}
\resizebox{0.85\textwidth}{!}{
\begin{tabular}{l|ccccc}
\toprule
\multirow{2}{*}{Method} &
\multicolumn{5}{c}{VIGOR Cross} \\
\cmidrule(lr){2-6}
& R@1 & R@5 & R@10 & R@1\% & Hit rate \\
\midrule
Temperature scaling~\cite{zhang2021temperature}
& 66.27 & 87.17 & 90.85 & \textbf{98.57} &75.70 \\

Ours
& \textbf{70.10} & \textbf{89.60} & \textbf{92.39} & 98.55 & \textbf{79.73}\\

Ours w/o reg
& 68.24 & 88.47 & 91.68 & \textbf{98.57} & 78.25\\

\bottomrule
\end{tabular}
}
\label{tab:add_ablate}
\end{table}

\subsection{Comparisons with adaptive-temperature methods}
\label{reb:adaptive_methods}
We compare CVGL adaptations of six adaptive-temperature methods with matched DINOv3 initialization, training data, and optimization settings. Table~\ref{tab:reb_adaptive_methods} summarizes their mechanisms and results. The comparison evaluates these adaptations within the same location-matching task and appearance-supervision framework.

\begin{table}[!htbp]
\centering\small
\caption{Adaptive-temperature methods with matched VIGOR Cross-Area inputs and supervision.}
\label{tab:reb_adaptive_methods}
\setlength{\tabcolsep}{4pt}
\begin{tabular}{l@{\hspace{7pt}}p{0.46\linewidth}rr}
\toprule
Method & Mechanism & Original & FLUX \\
\midrule
TempNet~\cite{qiu2024tempnet} & Anchor-temperature predictor for a distributionally robust objective & 61.86 & 58.47 \\
iSogCLR~\cite{qiu2023not} & Per-training-example temperatures for a distributionally robust objective & 57.68 & 54.34 \\
DySTreSS~\cite{manna2023dystress} & Pair-similarity modulation & 29.66 & 26.43 \\
MM-TS~\cite{sheludzko2026mmts} & Training schedule with a cluster-frequency shift & 48.34 & 42.95 \\
TeMo~\cite{duka2026temo} & Pair-similarity modulation with cross- and within-view alignment & 62.92 & 48.42 \\
AMCL~\cite{wang2024amcl} & Three-head pair-interaction adaptation & \multicolumn{2}{c}{Training collapse} \\
ProbInfoNCE & Additive image scales & \textbf{70.10} & \textbf{66.69} \\
\bottomrule
\end{tabular}
\end{table}

\textbf{The substantive differences concern the modeled variables, learning objectives, and retrieval scores.} The following comparisons explain how each method in Table~\ref{tab:reb_adaptive_methods} relates to our endpoint-additive formulation.

\paragraph{TempNet.}
TempNet predicts anchor temperatures for a KL-distributionally robust objective. ProbInfoNCE combines separately predicted query and reference scales, so its denominator depends on the candidate reference as well as the query. This implements the two-endpoint variation model underlying Eq.~\eqref{eq:likelihood_ratio}.

\paragraph{iSogCLR.}
iSogCLR learns individualized temperature variables indexed by training examples through KL-distributionally robust optimization. ProbInfoNCE predicts scales from image features, including unseen queries and references. Its additive score has the exact log-density-ratio interpretation in Eq.~\eqref{eq:likelihood_ratio}, followed by the specified matching model's contrastive NLL in Eqs.~\eqref{eq:probinfo_prob_q2r}--\eqref{eq:probinfo_loss_r2q}.

\paragraph{DySTreSS.}
DySTreSS modulates temperature from pairwise cosine similarity to control contrastive repulsion. Our scales are predicted separately from each image's pre-normalization features. Consequently, pairs with equal cosine similarity can receive different native scores through their different learned image scales.

\paragraph{MM-TS.}
MM-TS uses a cluster-frequency-dependent training schedule. ProbInfoNCE learns scales for individual observations, whose additive combination enters both contrastive logits and native retrieval scoring. The distinction is between a training schedule informed by cluster frequency and an observation-dependent matching model.

\paragraph{TeMo.}
TeMo combines cosine-based temperature modulation with cross- and within-modal alignment. Our Dual and q2q objectives likewise organize cross- and within-view consistency. The scoring distinction lies in our independently predicted image scales and their additive combination derived from the endpoint-perturbation model.

\paragraph{AMCL.}
AMCL models head-wise pair uncertainty from interactions between transformed feature vectors within an MLE-derived objective. Our independently predicted image scales preserve covariance addition under the stated perturbation model and require only one extra cached scalar per image for retrieval. The distinction therefore includes both the uncertainty parameterization and its use in matching.

The tested AMCL adaptation uses its three-head implementation with the DINOv3-initialized CVGL encoder. Corresponding temperatures are applied to positive and top-$k$ negative similarities, with temperature regularization. In this adaptation, temperatures approach zero and cosine similarities between different inputs approach one. We report this outcome as training collapse, rather than assigning a retrieval score or generalizing it to other AMCL configurations.

\paragraph{Anchor-only uncertainty.}
\citet{zhang2021temperature} use an input-dependent anchor temperature shared across its candidates. The query-only control in Table~\ref{tab:reb_parameterizations} implements this anchor-scaling idea. ProbInfoNCE includes the reference observation's scale as well, connecting two-endpoint variation to candidate-dependent retrieval. The reference-only and multiplicative controls further test whether reference information alone explains the improvement.

\textbf{ProbInfoNCE achieves the highest recall under both query conditions among the tested adaptations.} Together, Tables~\ref{tab:reb_parameterizations} and~\ref{tab:reb_adaptive_methods} support using the score derived from two location-matched observations with independently predicted scales. The comparison is specific to the matched CVGL training setup.

\subsection{Joint effect of objective and appearance supervision}
\label{reb:cav_controls}
Table~\ref{tab:vigor_appearance} compares the objectives under four matched VIGOR training strategies. ProbInfoNCE improves original and FLUX-edited retrieval even when both models train on original queries alone. Appearance supervision substantially improves edited-query recall under both objectives. Adding q2q to Dual raises original and FLUX-edited recall by 0.84 and 2.68 pp with ProbInfoNCE, whereas recall with InfoNCE decreases by 1.33 and 1.11 pp. This interaction is consistent with adaptive scoring supporting the use of the same-location consistency signal.

Table~\ref{tab:reb_cav_controls} extends the matched comparison to CAV-Geo.

\begin{table}[!htbp]
\centering\small
\caption{Matched InfoNCE and ProbInfoNCE comparisons on CAV-Geo. Dual and Dual+q2q use original and FLUX-edited training queries. The Cross-Continent Original-only comparison and Dual+q2q use batch 256 and an 80-epoch schedule (Appendix~\ref{appendix:training}).}
\label{tab:reb_cav_controls}
\begin{tabular}{llcccc}
\toprule
& & \multicolumn{2}{c}{InfoNCE} & \multicolumn{2}{c}{ProbInfoNCE} \\
Split & Strategy & Original & FLUX & Original & FLUX \\
\midrule
Cross-Continent & Original only & 14.75 & 0.79 & 20.41 & 0.86 \\
Cross-Continent & Dual & 16.47 & 12.62 & 19.11 & 15.24 \\
Cross-Continent & Dual+q2q & 18.78 & 15.39 & \textbf{22.02} & \textbf{18.32} \\
Same-Area & Dual & 62.61 & 56.74 & 65.06 & 60.84 \\
Same-Area & Dual+q2q & 62.66 & 56.48 & \textbf{67.35} & \textbf{63.58} \\
\bottomrule
\end{tabular}
\end{table}

The Original-only Cross-Continent comparison isolates the objective with no edited training queries. ProbInfoNCE improves original and edited recall by 5.66 and 0.07 pp in this setting. Moving from Original-only ProbInfoNCE to its full appearance-supervised training setup increases original and edited recall by 1.61 and 17.46 pp. Under matched Dual+q2q training, ProbInfoNCE improves original and edited recall by 3.24 and 2.93 pp on Cross-Continent and by 4.69 and 7.10 pp on Same-Area. These comparisons show how the objective and appearance supervision each support retrieval from observations of the same location.

On Same-Area, ProbInfoNCE has higher recall under Dual+q2q than under Dual on both query conditions. For InfoNCE, original-query recall rises by 0.05 pp and edited-query recall drops by 0.26 pp. These strategy comparisons complement the controlled VIGOR interaction. The training and checkpoint-selection protocols for the CAV-Geo results are detailed in Appendix~\ref{appendix:training}, and the Cross-Continent comparison by city is reported in Appendix~\ref{reb:cities}.

\subsection{Inference scoring and cross-editor transfer}
\label{reb:cross_editor}
Table~\ref{tab:inference_score} holds the trained ProbInfoNCE model fixed and compares cosine and pair-dependent ranking. The native score improves original-query recall in all nine settings.

\begin{table}[!hbp]
\centering
\tiny
\caption{Fixed-checkpoint inference scoring on original queries, R@1 (\%). Both rows use the same ProbInfoNCE checkpoint within each column.}
\setlength{\tabcolsep}{3.5pt}
\resizebox{\textwidth}{!}{
\begin{tabular}{l|ccccccccc}
\toprule
Score & VIGOR S & VIGOR C & CAV-Geo S & CAV-Geo C & USA & ACT V & ACT T & USA$\rightarrow$ACT & ACT$\rightarrow$USA \\
\midrule
Cosine $q_i^\top r_j$ & 81.26 & 69.33 & 66.33 & 20.55 & 99.11 & 92.08 & 73.49 & 64.84 & 54.29 \\
Pair-dependent $q_i^\top r_j/\tau_{ij}$ & \textbf{81.92} & \textbf{70.10} & \textbf{67.33} & \textbf{20.82} & \textbf{99.24} & \textbf{92.56} & \textbf{74.06} & \textbf{65.65} & \textbf{55.72} \\
\bottomrule
\end{tabular}
}
\label{tab:inference_score}
\end{table}

We re-edit the full VIGOR Cross-Area test split with Qwen-Image-2.1~\cite{qwen2026image21} and evaluate the existing checkpoints on the same test locations and retrieval protocol. Training continues to use the original and FLUX-edited images, without Qwen training or fine-tuning. The second editor tests whether location matching generalizes beyond the synthetic appearance variations supplied during training.

Table~\ref{tab:reb_cross_editor} also separates learned-embedding gains from inference-scoring gains. The two ProbInfoNCE columns use the same checkpoint and embeddings, changing only the scoring rule. The InfoNCE column uses the separately InfoNCE-trained checkpoint under the matched training configuration.

\begin{table}[!htbp]
\centering\small
\caption{VIGOR Cross-Area representation and scoring comparison under Dual+q2q training. Qwen appears only at evaluation. Embedding gain compares the two cosine columns. Scoring gain compares native and cosine ranking of the same ProbInfoNCE checkpoint.}
\label{tab:reb_cross_editor}
\setlength{\tabcolsep}{6pt}
\begin{tabular}{lrrrrr}
\toprule
& InfoNCE & \multicolumn{2}{c}{ProbInfoNCE} & \multicolumn{2}{c}{Gain (pp)} \\
Test queries & Cosine & Cosine & Native & Embeddings & Scoring \\
\midrule
Original & 65.57 & 69.33 & \textbf{70.10} & +3.76 & +0.77 \\
FLUX & 61.80 & 64.56 & \textbf{66.69} & +2.76 & +2.13 \\
Qwen & 63.01 & 65.46 & \textbf{67.36} & +2.45 & +1.90 \\
\bottomrule
\end{tabular}
\end{table}

\textbf{The gains arise from both better learned embeddings and useful scale-dependent scoring at inference.} ProbInfoNCE outperforms InfoNCE even when both use cosine retrieval, and native scoring further improves the same ProbInfoNCE checkpoint on all three query conditions (Table~\ref{tab:reb_cross_editor}). The scoring benefit is larger on edited queries than on original queries. Native scoring reduces the original-to-FLUX drop from 4.77 to 3.41 pp and the original-to-Qwen drop from 3.87 to 2.74 pp, providing evidence that the learned scales help adjust matching evidence under appearance change.

Both gains persist on Qwen edits without Qwen fine-tuning. The fidelity checks in Appendix~\ref{appendix:simialrity} address whether editing preserves the location cues needed for this evaluation. Transfer to naturally captured weather and daylight variation remains unmeasured (Appendix~\ref{appendx:limitation}).

\subsection{Backbone and initialization}
\label{reb:backbones}
To test whether the advantage depends on DINOv3 initialization or a single backbone, we compare objectives with ImageNet-initialized ConvNeXt-B and ResNet-50 on VIGOR Cross-Area. This tests whether the same location-preserving objective remains useful when the representation family or pretraining changes. Each row in Table~\ref{tab:reb_backbones} holds the backbone, initialization, training data, and supervision fixed between objectives. The ImageNet-22K setting also covers the initialization used by Sample4Geo~\cite{deuser2023sample4geo}. The existing DINOv3 comparison is available in Table~\ref{tab:vigor_appearance} and is not repeated here.

\begin{table}[!htbp]
\centering\small
\caption{Additional backbone and initialization comparisons on VIGOR Cross-Area.}
\label{tab:reb_backbones}
\setlength{\tabcolsep}{6pt}
\begin{tabular}{llrrrr}
\toprule
& & \multicolumn{2}{c}{InfoNCE} & \multicolumn{2}{c}{ProbInfoNCE} \\
Backbone & Initialization & Original & FLUX & Original & FLUX \\
\midrule
ConvNeXt-B & ImageNet-1K & 58.99 & 53.95 & \textbf{59.92} & \textbf{55.20} \\
ConvNeXt-B & ImageNet-22K & 63.41 & 58.16 & \textbf{66.47} & \textbf{61.20} \\
ResNet-50 & ImageNet-1K & 25.99 & 21.30 & \textbf{32.90} & \textbf{26.67} \\
\bottomrule
\end{tabular}
\end{table}

\textbf{ProbInfoNCE's advantage extends beyond DINOv3 initialization and the ConvNeXt-B backbone.} It improves both query conditions in all three additional comparisons, including ImageNet-initialized ResNet-50 (Table~\ref{tab:reb_backbones}). The magnitude varies across architectures and initializations, while the direction is consistent. Together with the original matched DINOv3 controls, these results support the objective's usefulness across the tested representation-learning settings.

\noindent
\begin{minipage}{\linewidth}
\textbf{Original-only comparisons on CVUSA and CVACT.} Tab.~\ref{tab:dinov3_ablate} compares Sample4Geo, an InfoNCE model with DINOv3 initialization, and our method on CVUSA and CVACT. All three use original queries without appearance augmentation. The DINOv3-initialized InfoNCE model improves R@1 over Sample4Geo, and our method further improves R@1 in all five settings.

\par\medskip
\begingroup
\captionsetup{type=table}
\centering
\small
\caption{Ablation of DINOv3 initialization and ProbInfoNCE on CVUSA and CVACT. We report R@1 (\%) using only original queries, without appearance augmentation.}
\setlength{\tabcolsep}{5pt}
\resizebox{0.85\textwidth}{!}{
\begin{tabular}{lccccc}
\toprule
Method & CVUSA & CVACT Val & CVACT Test & CVUSA$\rightarrow$CVACT & CVACT$\rightarrow$CVUSA \\
\midrule
Sample4Geo~\cite{deuser2023sample4geo} & 98.68 & 90.35 & 71.51 & 56.62 & 44.95 \\
InfoNCE + DINOv3 init. & 98.86 & 91.27 & 72.89 & 60.12 & 49.03 \\
Ours & \textbf{99.24} & \textbf{92.56} & \textbf{74.06} & \textbf{65.65} & \textbf{55.72} \\
\bottomrule
\end{tabular}
}\label{tab:dinov3_ablate}
\par
\endgroup
\end{minipage}
\par\medskip

\FloatBarrier
\section{\texorpdfstring{Proof of Eq.~\eqref{eq:expected_distance}}{Proof of the expected-distance identity}}
\label{appendix:proof}

We show that the auxiliary uncertainty model yields the same second-moment identity as Eq.~\eqref{eq:robustness_decomp}. Let
\begin{equation}
    s_i^q=q_i+\epsilon_i^q,
    \qquad
    s_j^r=r_j+\epsilon_j^r,
\end{equation}
where
\begin{equation}
    \mathbb{E}[\epsilon_i^q]=0,
    \qquad
    \mathbb{E}[\epsilon_j^r]=0,
    \qquad
    \operatorname{Var}(\epsilon_i^q)=\Sigma_i^q,
    \qquad
    \operatorname{Var}(\epsilon_j^r)=\Sigma_j^r.
\end{equation}
Assume that $\epsilon_i^q$ and $\epsilon_j^r$ are independent, or more generally uncorrelated. Then
\begin{equation}
    \operatorname{Cov}(\epsilon_i^q,\epsilon_j^r)=0.
\end{equation}
Thus,
\begin{equation}
    \mathbb{E}[s_i^q]=q_i,
    \qquad
    \mathbb{E}[s_j^r]=r_j,
\end{equation}
and
\begin{equation}
    \operatorname{Var}(s_i^q)=\Sigma_i^q,
    \qquad
    \operatorname{Var}(s_j^r)=\Sigma_j^r.
\end{equation}

Applying $\mathbb{E}\|U\|_2^2=\|\mathbb{E}U\|_2^2+\operatorname{tr}(\operatorname{Var}(U))$ to $U=s_i^q-s_j^r$ gives
\begin{align}
    \mathbb{E}\!\left[\lVert s_i^q-s_j^r\rVert_2^2\right]
    &=
    \operatorname{tr}\!\left(\Sigma_i^q\right)
    +
    \operatorname{tr}\!\left(\Sigma_j^r\right)
    +
    \lVert q_i-r_j\rVert_2^2 
\end{align}
which proves Eq.~\eqref{eq:expected_distance}.

\FloatBarrier
\section{Probabilistic Motivation for ProbInfoNCE}
\label{appendix:derivation}

We provide an additional probabilistic motivation for the proposed uncertainty-normalized
contrastive objective. Let $q_i,r_j\in\mathbb{R}^d$ denote the deterministic
query and reference embeddings, respectively. We assume that both embeddings
are $\ell_2$-normalized, i.e., $\|q_i\|_2=\|r_j\|_2=1$. Their stochastic
counterparts are modeled as
\begin{equation}
    s_i^q = q_i + \epsilon_i^q,
    \qquad
    s_j^r = r_j + \epsilon_j^r,
\end{equation}
where $\epsilon_i^q$ and $\epsilon_j^r$ are independent zero-mean noises as in Section~\ref{sec:setup}.

Following Eq.~\eqref{eq:expected_distance}, the expected squared distance
between the stochastic embeddings can be written as
\begin{equation}
    \mathbb{E}
    \left[
    \|s_i^q-s_j^r\|_2^2
    \right]
    =
    \|q_i-r_j\|_2^2
    +
    \operatorname{tr}(\Sigma_i^q)
    +
    \operatorname{tr}(\Sigma_j^r).
\end{equation}
We summarize the embedding uncertainty by learned scalar scores. Since these
scores are learned and are used only as an effective contrastive uncertainty
scale, any fixed global factor, such as the embedding dimension $d$, can be
absorbed into the uncertainty parameterization. Therefore, we define the
effective pairwise uncertainty as
\begin{equation}
    \tau_{ij}
    =
    \sigma_\theta(q_i)
    +
    \sigma_\theta(r_j)
    +
    \varepsilon,
    \qquad
    \varepsilon>0,
    \label{eq:pairwise_uncertainty}
\end{equation}
where $\sigma_\theta(\cdot)$ is a learnable uncertainty predictor. In this auxiliary model, $\sigma_\theta(\cdot)$ serves as a learned scalar variance surrogate, not a direct estimate of embedding covariance.

Define the stochastic difference variable
\begin{equation}
    \Delta_{ij}
    =
    s_i^q-s_j^r.
\end{equation}
For a scoring interpretation, we use the local isotropic Gaussian approximation
\begin{equation}
    \Delta_{ij}
    \sim
    \mathcal{N}
    \left(
    q_i-r_j,
    \tau_{ij} I_d
    \right).
    \label{eq:delta_gaussian}
\end{equation}
This form uses $\tau_{ij}$ as the effective per-dimension uncertainty. If one
instead starts from a raw trace-level uncertainty, the corresponding covariance
would be $(\tau_{ij}^{\mathrm{tr}}/d)I_d$. Because $\tau_{ij}$ is learned, this
fixed factor can be absorbed by redefining
$\tau_{ij}=\tau_{ij}^{\mathrm{tr}}/d$.

To score the compatibility of a pair, we evaluate the density of $\Delta_{ij}$ at zero:
\begin{align}
    \log p(\Delta_{ij}=0\mid q_i,r_j)
    &=
    -\frac{d}{2}\log(2\pi\tau_{ij})
    -
    \frac{1}{2}
    (q_i-r_j)^\top
    (\tau_{ij}I_d)^{-1}
    (q_i-r_j) \\
    &=
    C
    -
    \frac{d}{2}\log \tau_{ij}
    -
    \frac{1}{2\tau_{ij}}
    \|q_i-r_j\|_2^2,
    \label{eq:gaussian_log_density}
\end{align}
where $C=-\frac{d}{2}\log(2\pi)$ is independent of the candidate index $j$.

Since $q_i$ and $r_j$ are unit-normalized,
\begin{equation}
    \|q_i-r_j\|_2^2
    =
    \|q_i\|_2^2
    +
    \|r_j\|_2^2
    -
    2q_i^\top r_j
    =
    2-2q_i^\top r_j.
    \label{eq:unit_distance_identity}
\end{equation}
Substituting Eq.~\eqref{eq:unit_distance_identity} into
Eq.~\eqref{eq:gaussian_log_density} gives
\begin{align}
    \log p(\Delta_{ij}=0\mid q_i,r_j)
    &=
    C
    -
    \frac{d}{2}\log \tau_{ij}
    -
    \frac{1}{2\tau_{ij}}
    \left(2-2q_i^\top r_j\right) \\
    &=
    C
    +
    \frac{q_i^\top r_j}{\tau_{ij}}
    -
    \frac{1}{\tau_{ij}}
    -
    \frac{d}{2}\log \tau_{ij}.
    \label{eq:full_gaussian_score}
\end{align}

Eq.~\eqref{eq:full_gaussian_score} contains one similarity-dependent term,
$\frac{q_i^\top r_j}{\tau_{ij}}$, and two uncertainty-only terms,
$-\frac{1}{\tau_{ij}}$ and $-\frac{d}{2}\log\tau_{ij}$. Since $\tau_{ij}$
depends on the candidate $r_j$, these uncertainty-only terms are also
candidate-dependent and do not cancel in a softmax over reference candidates.
Therefore, directly using the full Gaussian log-density as the contrastive
logit would allow the uncertainty predictor to rank candidates through
uncertainty-only effects, rather than only modulating the reliability of the
semantic similarity.

To isolate the similarity-dependent evidence, we define the matching evidence
as a likelihood ratio against a zero-similarity baseline with the same
uncertainty level. Specifically, let $p_0(\Delta_{ij}=0\mid\tau_{ij})$ denote
the density under a baseline pair whose uncertainty is $\tau_{ij}$ but whose
cosine similarity is zero, i.e., $q_i^\top r_j=0$. From
Eq.~\eqref{eq:full_gaussian_score}, the baseline log-density is
\begin{equation}
    \log p_0(\Delta_{ij}=0\mid\tau_{ij})
    =
    C
    -
    \frac{1}{\tau_{ij}}
    -
    \frac{d}{2}\log \tau_{ij}.
    \label{eq:null_log_density}
\end{equation}
The log-likelihood ratio is therefore
\begin{align}
    \log
    \frac{
    p(\Delta_{ij}=0\mid q_i,r_j)
    }{
    p_0(\Delta_{ij}=0\mid\tau_{ij})
    }
    &=
    \frac{q_i^\top r_j}{\tau_{ij}}.
    \label{eq:likelihood_ratio}
\end{align}

This likelihood-ratio formulation removes the candidate-dependent
uncertainty-only terms by construction while preserving the
similarity-dependent term normalized by pairwise uncertainty. Under this model, the log-density ratio is exactly the logit implemented by ProbInfoNCE. The reference has the same scale as the candidate pair, so the scale-only terms cancel. Zero cosine specifies the reference without imposing orthogonality on actual negatives. The isotropic scales are variance-like effective quantities. Their statistical calibration is a separate question. We use the resulting score
\begin{equation}
    g_{ij}^{q\rightarrow r}
    =
    \frac{q_i^\top r_j}{\tau_{ij}}.
    \label{eq:probinfo_score}
\end{equation}

The conditional probability that reference $r_j$ matches query $q_i$ is modeled
by a softmax over all reference candidates:
\begin{equation}
    p_\theta(j\mid q_i)
    =
    \frac{
    \exp(g_{ij}^{q\rightarrow r})
    }{
    \sum_{k=1}^{N}
    \exp(g_{ik}^{q\rightarrow r})
    }.
    \label{eq:probinfo_prob_q2r}
\end{equation}
Maximizing the likelihood of the positive reference $r_i$ yields the
query-to-reference loss
\begin{equation}
    \ell_i^{q\rightarrow r}
    =
    -\log
    \frac{
    \exp(q_i^\top r_i / \tau_{ii})
    }{
    \sum_{j=1}^{N}
    \exp(q_i^\top r_j / \tau_{ij})
    }.
    \label{eq:probinfo_loss_q2r}
\end{equation}

The reverse direction is defined analogously. For the pair $(r_i,q_j)$, the
corresponding uncertainty is
\begin{equation}
    \tau_{ji}
    =
    \sigma_\theta(q_j)
    +
    \sigma_\theta(r_i)
    +
    \varepsilon.
    \label{eq:reverse_uncertainty}
\end{equation}
Thus, the reference-to-query loss is
\begin{equation}
    \ell_i^{r\rightarrow q}
    =
    -\log
    \frac{
    \exp(r_i^\top q_i / \tau_{ii})
    }{
    \sum_{j=1}^{N}
    \exp(r_i^\top q_j / \tau_{ji})
    }.
    \label{eq:probinfo_loss_r2q}
\end{equation}

Finally, including the uncertainty regularizer in Eq.~\eqref{eq:prob_infonce}, the bidirectional ProbInfoNCE loss is
\begin{equation}
    \mathcal{L}_{\mathrm{ProbInfoNCE}}
    =
    \frac{1}{2N}
    \sum_{i=1}^{N}
    \left(
    \ell_i^{q\rightarrow r}
    +
    \ell_i^{r\rightarrow q}
    \right)
    +
    \frac{\lambda}{2N}\sum_{i=1}^{N}
    \left[\sigma_\theta(q_i)+\sigma_\theta(r_i)\right].
    \label{eq:probinfo_loss}
\end{equation}
The softmax model and its bidirectional negative log-likelihood specify the contrastive term. The scale penalty is added separately, and the training configuration in Appendix~\ref{appendix:training} also uses label smoothing. Appendix~\ref{reb:parameterizations} evaluates alternative scale structures under matched supervision.
\FloatBarrier
\section{Image Editing}
\label{appendix:edit}
Our dataset contains cities worldwide, including Johannesburg, London, Rio, Sydney, Taipei, Tokyo, Chicago, New York, San Francisco, Seattle, and Vancouver. Depending on the GPS location, we do not include snowy settings for Taipei, Johannesburg, Rio, San Francisco, and Sydney. We have the following choices:

\noindent
\begin{minipage}[t]{0.48\linewidth}
\textbf{Cities with snow edits:}
  \begin{itemize}[leftmargin=1.5em,itemsep=0pt,parsep=0pt,topsep=4pt]
      \item rain
      \item fog
      \item night
      \item rain + fog
      \item rain + night
      \item fog + night
      \item rain + fog + night
      \item snow
      \item snow + fog
      \item snow + night
      \item snow + fog + night
  \end{itemize}
\end{minipage}\hfill
\begin{minipage}[t]{0.48\linewidth}
\textbf{Cities without snow edits:}
  \begin{itemize}[leftmargin=1.5em,itemsep=0pt,parsep=0pt,topsep=4pt]
      \item rain
      \item fog
      \item night
      \item rain + fog
      \item rain + night
      \item fog + night
      \item rain + fog + night
  \end{itemize}
\end{minipage}

We sample the choices with equal probability and let the editing model change the weather or time of day. For each input query, we provide FLUX.2 [klein] 9B with a text prompt specifying the sampled conditions and retain all default inference settings, including CFG and the number of steps. We do not manually override other generation parameters. The final distribution of weather conditions is shown in Tab.~\ref{tab:weather_city_partition}.

\begin{table}[!hbp]
\centering
\caption{Per-city and partition-level weather condition distribution. Values are percentages.}
\label{tab:weather_city_partition}
\scriptsize
\setlength{\tabcolsep}{2.2pt}
\resizebox{\textwidth}{!}{
\begin{tabular}{lrrrrrrrrrrrr}
\toprule
City / Partition & N & Rain & Fog & Night & \shortstack{Rain+\\Fog} & \shortstack{Rain+\\Night} & \shortstack{Fog+\\Night} & \shortstack{Rain+\\Fog+\\Night} & Snow & \shortstack{Snow+\\Fog} & \shortstack{Snow+\\Night} & \shortstack{Snow+\\Fog+\\Night} \\
\midrule
Chicago & 25,479 & 8.79 & 9.35 & 9.49 & 8.85 & 8.82 & 8.96 & 9.28 & 9.12 & 8.85 & 9.16 & 9.33 \\
London & 22,383 & 8.69 & 9.42 & 9.34 & 8.89 & 8.85 & 8.95 & 9.23 & 9.24 & 8.87 & 9.11 & 9.40 \\
Johannesburg & 21,697 & 14.08 & 14.13 & 14.14 & 14.58 & 14.02 & 14.93 & 14.11 & 0.00 & 0.00 & 0.00 & 0.00 \\
Seattle & 23,751 & 8.82 & 9.41 & 9.39 & 8.80 & 8.83 & 8.97 & 9.23 & 9.17 & 8.93 & 9.11 & 9.33 \\
Taipei & 21,541 & 14.08 & 14.13 & 14.16 & 14.58 & 14.00 & 14.93 & 14.13 & 0.00 & 0.00 & 0.00 & 0.00 \\
New York & 27,769 & 8.93 & 9.36 & 9.52 & 8.85 & 8.85 & 8.92 & 9.27 & 9.10 & 8.91 & 9.14 & 9.15 \\
Rio & 20,365 & 14.11 & 14.10 & 14.17 & 14.63 & 13.99 & 14.98 & 14.03 & 0.00 & 0.00 & 0.00 & 0.00 \\
Vancouver & 21,567 & 8.62 & 9.37 & 9.34 & 8.92 & 8.88 & 9.03 & 9.25 & 9.25 & 8.87 & 9.05 & 9.43 \\
Sydney & 21,707 & 14.08 & 14.13 & 14.14 & 14.58 & 14.02 & 14.93 & 14.12 & 0.00 & 0.00 & 0.00 & 0.00 \\
Tokyo & 21,401 & 8.64 & 9.38 & 9.29 & 8.91 & 8.89 & 9.04 & 9.27 & 9.23 & 8.86 & 9.06 & 9.43 \\
San Francisco & 28,215 & 14.21 & 14.33 & 13.97 & 14.49 & 14.05 & 14.71 & 14.23 & 0.00 & 0.00 & 0.00 & 0.00 \\
\midrule
North America & 126,781 & 10.00 & 10.47 & 10.45 & 10.11 & 10.00 & 10.24 & 10.37 & 7.12 & 6.91 & 7.09 & 7.23 \\
Non-North America & 129,094 & 12.25 & 12.52 & 12.51 & 12.66 & 12.27 & 12.93 & 12.45 & 3.13 & 3.01 & 3.08 & 3.19 \\
\midrule
\textbf{Overall} & \textbf{255,875} & \textbf{11.14} & \textbf{11.51} & \textbf{11.49} & \textbf{11.40} & \textbf{11.14} & \textbf{11.60} & \textbf{11.42} & \textbf{5.11} & \textbf{4.94} & \textbf{5.07} & \textbf{5.19} \\
\bottomrule
\end{tabular}
}
\end{table}

\FloatBarrier
\section{Evidence for geolocation}
\label{appendix:simialrity}

\begin{table}[!hbp]
\centering
\small
\caption{SIFT inlier ratios, CLIP feature similarity, and DINOv3 patch-feature similarity.}
\setlength{\tabcolsep}{3.5pt}
\resizebox{\textwidth}{!}{
\begin{tabular}{cc|c|c}
\toprule
Average Inlier Ratio
& Weighted Average Inlier Ratio
& CLIP similarity
& DINOv3 similarity\\
\midrule
0.5999
& 0.7619 & 0.7660 & 0.8111 \\
\bottomrule
\end{tabular}
}
\label{tab:similarity}
\end{table}

We include the average inlier ratio, weighted average inlier ratio for SIFT+RANSAC, as well as CLIP feature similarity and DINOv3 patch-feature similarity between the original queries and edited queries in our CAV-Geo dataset in Tab.~\ref{tab:similarity}. The average inlier ratio is defined as 

\begin{equation*}
\left(\frac{\sum_{i=1}^N \frac{\text{number of inliers in pair }i }{\text{number of matches in pair }i}}{N}\right)
\end{equation*}

The weighted inlier ratio is defined as 

\begin{equation*}
\left(\frac{\sum_{i=1}^N\text{number of inliers in pair } i}{\sum_{i=1}^N \text{number of matches in pair }i}\right)
\end{equation*}

Both CLIP and DINOv3 similarities remain high after editing. CLIP~\cite{radford2021learning} assesses broad semantic similarity, while our DINOv3~\cite{simeoni2025dinov3} comparison uses patch features to assess local visual similarity. The high DINOv3 patch-feature similarity supports local visual consistency between original and edited queries. The weighted average inlier ratio is much higher than the simple average, which means that for the pairs with more points of interest (more confidence), the inlier ratio turns out to be higher, also representing strong structural similarity. 

In addition to quantitative numbers, we include additional visualizations to show that editing does not change the structure in Fig.~\ref{fig:dataset2} (random selection), Fig.~\ref{fig:SIFT} (lowest SIFT inlier ratio), Fig.~\ref{fig:CLIP} (lowest CLIP similarity), and Fig.~\ref{fig:DINO} (lowest DINOv3 similarity). Though there are some hallucinated patterns in transient objects, such as light sources (in \textcolor{red}{red} boxes) and changing the face direction of pedestrians (in \textcolor{red}{red} circles), we did not observe any structural changes altering the geolocation cues.

\textbf{MLLM judge.} As there is no existing method to detect whether the image editing changes geolocation cues, we use GPT6-Astra via Codex to directly inspect all 255,875 original-edited query pairs in CAV-Geo. We ask the MLLM ``Do the two provided images describe the same geolocation? Think carefully with the structures and layouts. Output 1 if yes and 0 otherwise.'' We average the response value from GPT6-Astra and get a value > 0.9999, meaning that GPT6-Astra consistently believes the image after editing still describes the same location. This agreement is an auxiliary consistency check on original-edited pairs and does not measure false-positive rates on mismatched locations. The feature, geometry, and visual checks assess the location-preserving premise of appearance supervision. Appendix~\ref{reb:cross_editor} separately evaluates transfer to a different editor.

\begin{figure}[p]
\centering
\includegraphics[width=0.95\textwidth,height=0.80\textheight,keepaspectratio]{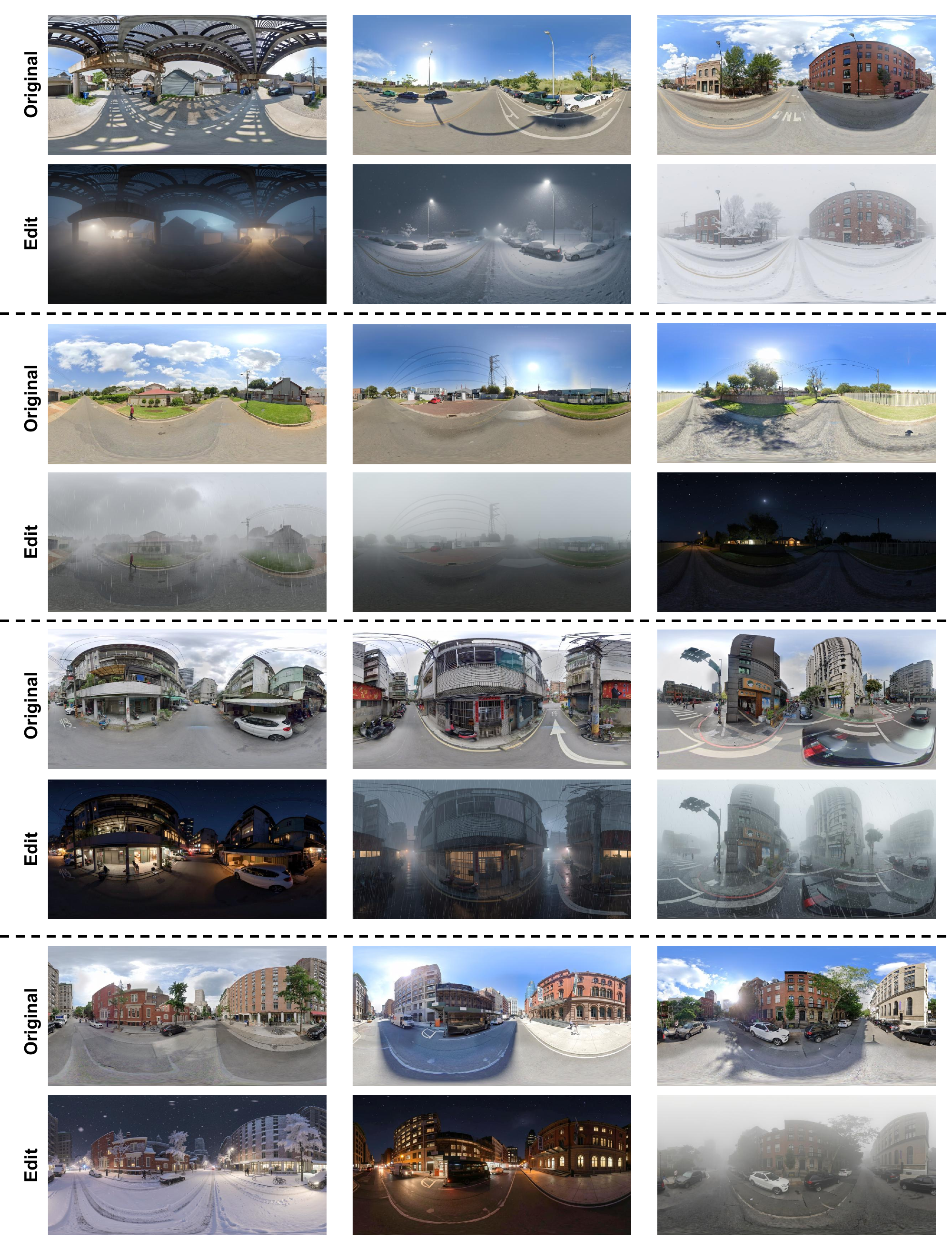}
\captionof{figure}{Additional comparisons of original street-view images and edited street-view images with random selection. Overall, we did not observe any geolocation cues, such as building and road structures, being changed.
}
\label{fig:dataset2}
\end{figure}

\begin{figure}[p]
\centering
\includegraphics[width=0.95\textwidth,height=0.80\textheight,keepaspectratio]{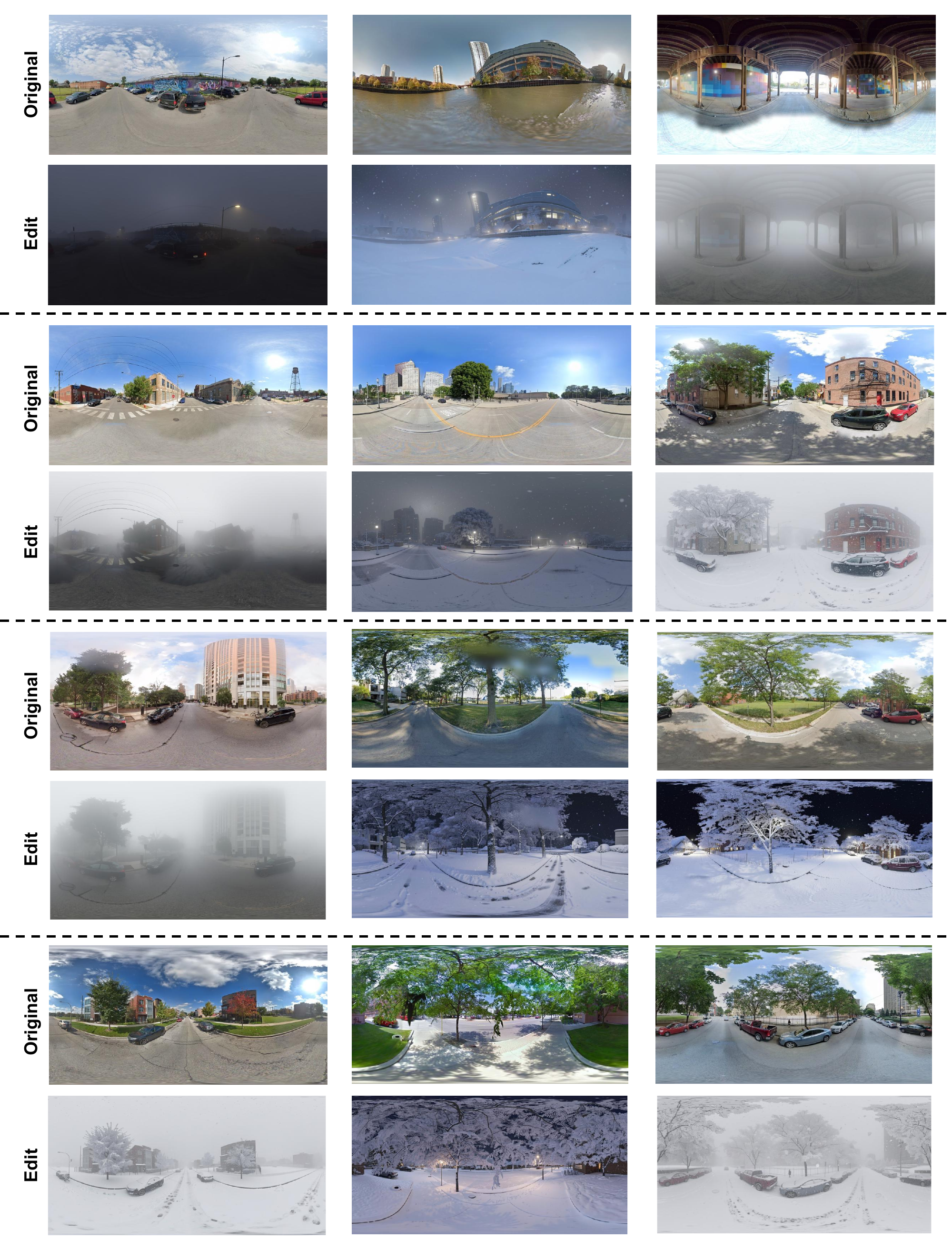}
\captionof{figure}{Additional comparisons of original street-view images and edited street-view images with the lowest SIFT inlier ratio (all 0). Overall, we did not observe any changes in geolocation cues, such as building and road structures.
}
\label{fig:SIFT}
\end{figure}

\begin{figure}[p]
\centering
\includegraphics[width=0.95\textwidth,height=0.80\textheight,keepaspectratio]{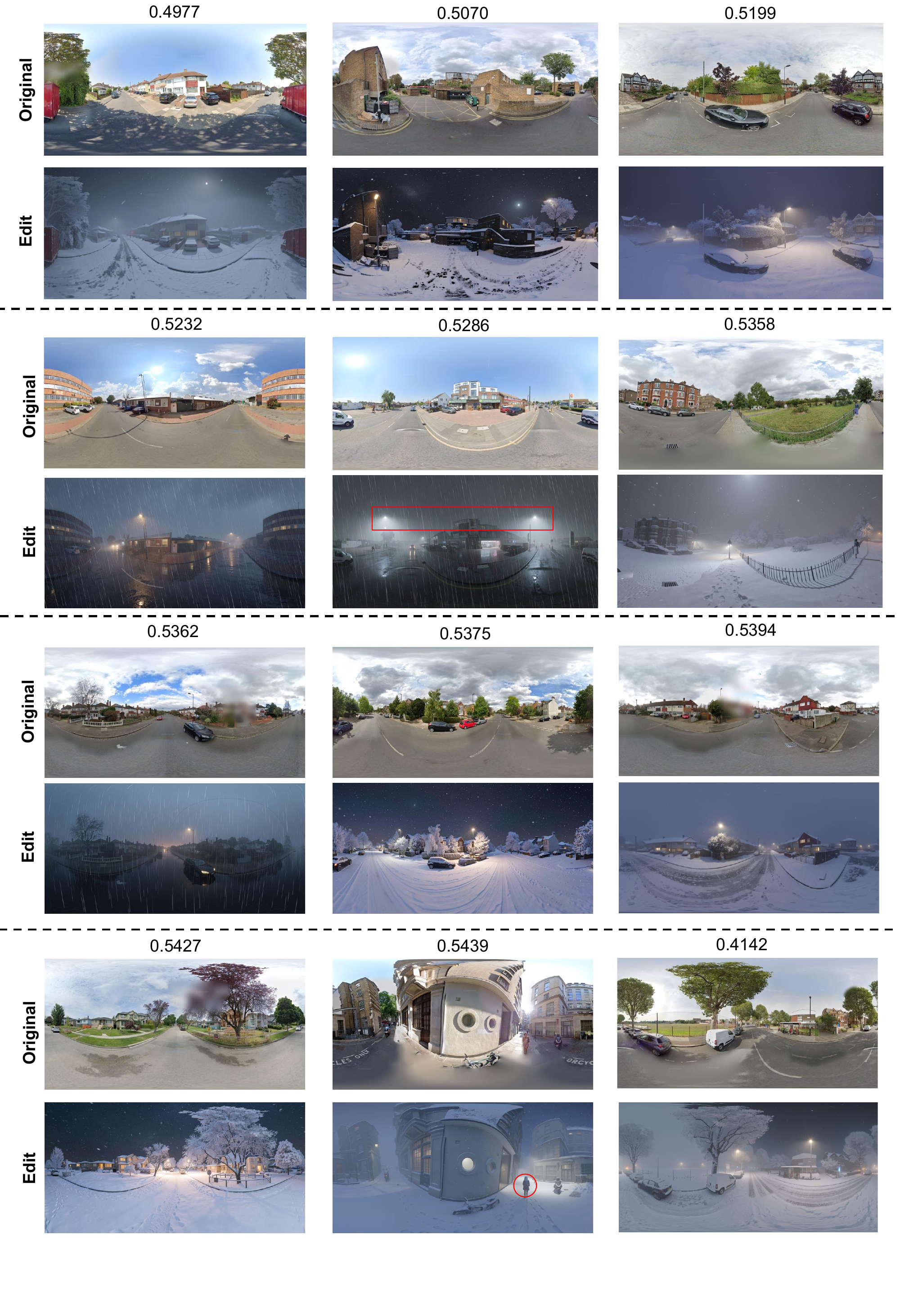}
\captionof{figure}{Additional comparisons of original street-view images and edited street-view images with the lowest CLIP similarity. Numbers indicate CLIP similarity. The \textcolor{red}{red} box marks a hallucinated light source. The \textcolor{red}{red} circle marks a case where FLUX changes a person from facing toward the camera to facing away. However, there are no structural differences. Overall, we did not observe any geolocation cues, such as building and road structures, being changed.
}
\label{fig:CLIP}
\end{figure}

\begin{figure}[p]
\centering
\includegraphics[width=0.95\textwidth,height=0.80\textheight,keepaspectratio]{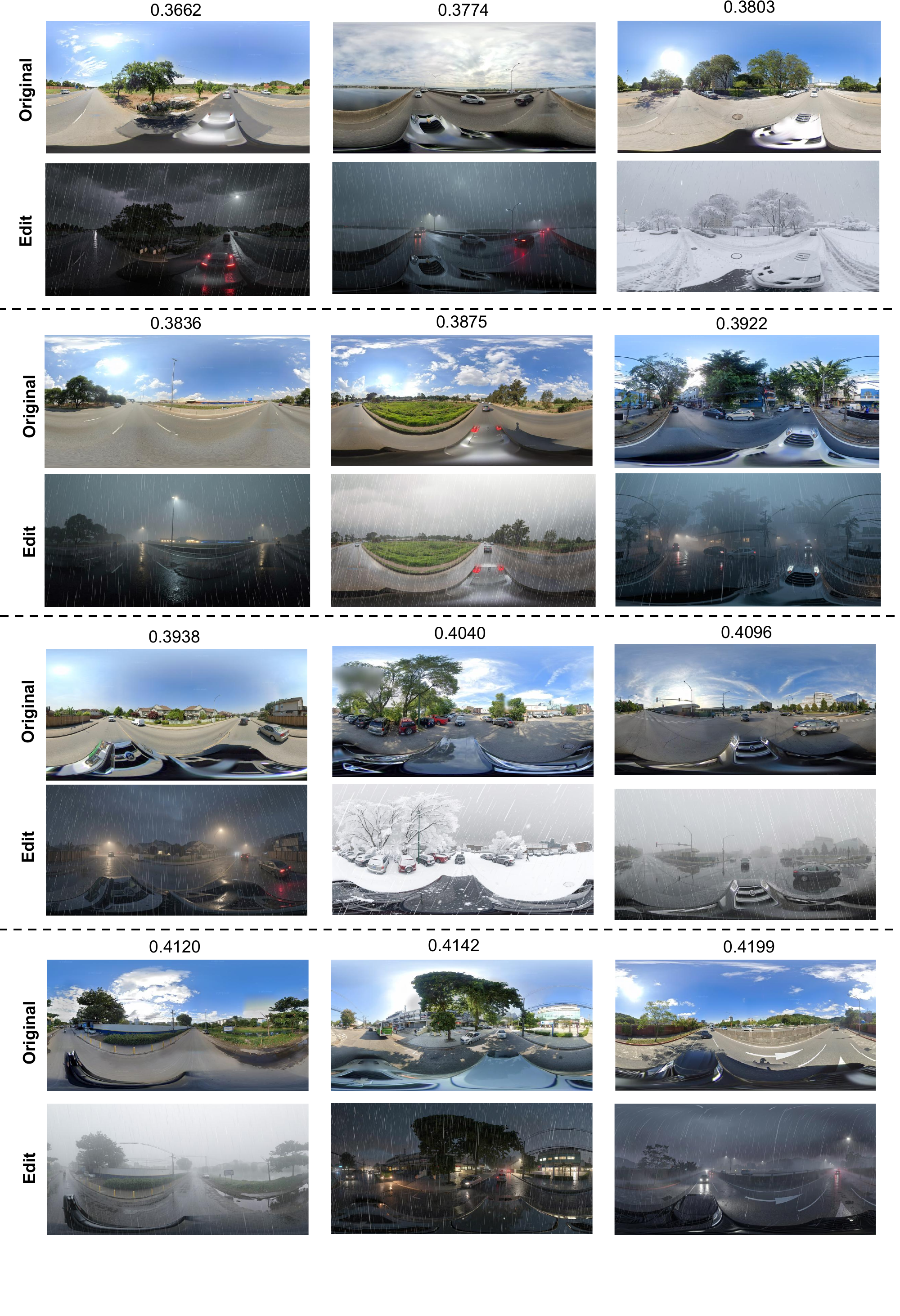}
\captionof{figure}{Additional comparisons of original street-view images and edited street-view images with the lowest DINOv3 similarity. Numbers indicate DINOv3 similarity. Overall, we did not observe any geolocation cues, such as building and road structures, being changed.
}
\label{fig:DINO}
\end{figure}

\FloatBarrier
\section{Dataset Details}
\label{appendix:dataset}

\begin{table}[!hbp]

\caption{Detailed training and testing split statistics of the proposed CAV-Geo dataset. ``NA'' is short for ``North American''.}
\centering
\begin{tabular}{c|c|cc|cc}
\toprule
\multicolumn{2}{c|}{} & \multicolumn{2}{c|}{Same-Area} & \multicolumn{2}{c}{Cross-Continent} \\
\multicolumn{2}{c|}{} & Number & City & Number & City \\ \midrule
\multirow{2}{*}{Train} & Reference & 439,846 & All & 277,742 &\multirow{2}{*}{Outside NA} \\ 
 & Query Locations & 128,056 & All & 129,094 & \\ \midrule
\multirow{2}{*}{Test} & Reference & 439,846 & All & 162,104 & \multirow{2}{*}{NA} \\
 & Query Locations & 127,819 & All & 126,781 & \\ \bottomrule
\end{tabular}
\label{tab:dataset_split}
\end{table}

Satellite-image collection and the definitions of the main-positive and three semi-positive reference tiles follow exactly the VIGOR protocol~\cite{zhu2021vigor}. Table~\ref{tab:dataset_split} details the distribution of training and testing samples across the same-area and cross-continent settings. Notably, each query location has an image pair: a clear-weather ground query image and its weather-augmented counterpart. Recall that cities outside North America are Johannesburg, London, Rio De Janeiro, Sydney, Taipei, and Tokyo, while North American cities are Chicago, New York, San Francisco, Seattle, and Vancouver. This setup supports evaluation on both original clear-weather queries and queries with synthetic weather and daylight changes, as shown in Table~\ref{tab:cvgac}. Note that we use the Non-NA $\rightarrow$ NA as the default cross-continent split because it creates a challenging out-of-distribution test.

We use Google Maps Platform content under the Google Maps Platform Terms of Service and Google Maps Platform Service Specific Terms, rather than an open-source dataset license. We will provide two ways to make the dataset accessible. First, the exact API calls and editing code with a fixed random seed to reproduce will be provided. Second, we will follow VIGOR~\cite{zhu2021vigor} to follow the constraints of Google Maps Platform. We will create a direct application form so that a research-only, non-commercial academic institute can apply with the agreement of no distribution (see Fig.~\ref{fig:form}). It is important to notice that images downloaded from the Google Maps Platform API belong to Google as their assets.

\begin{figure}[p]
\centering
\includegraphics[width=0.85\textwidth,height=0.78\textheight,keepaspectratio]{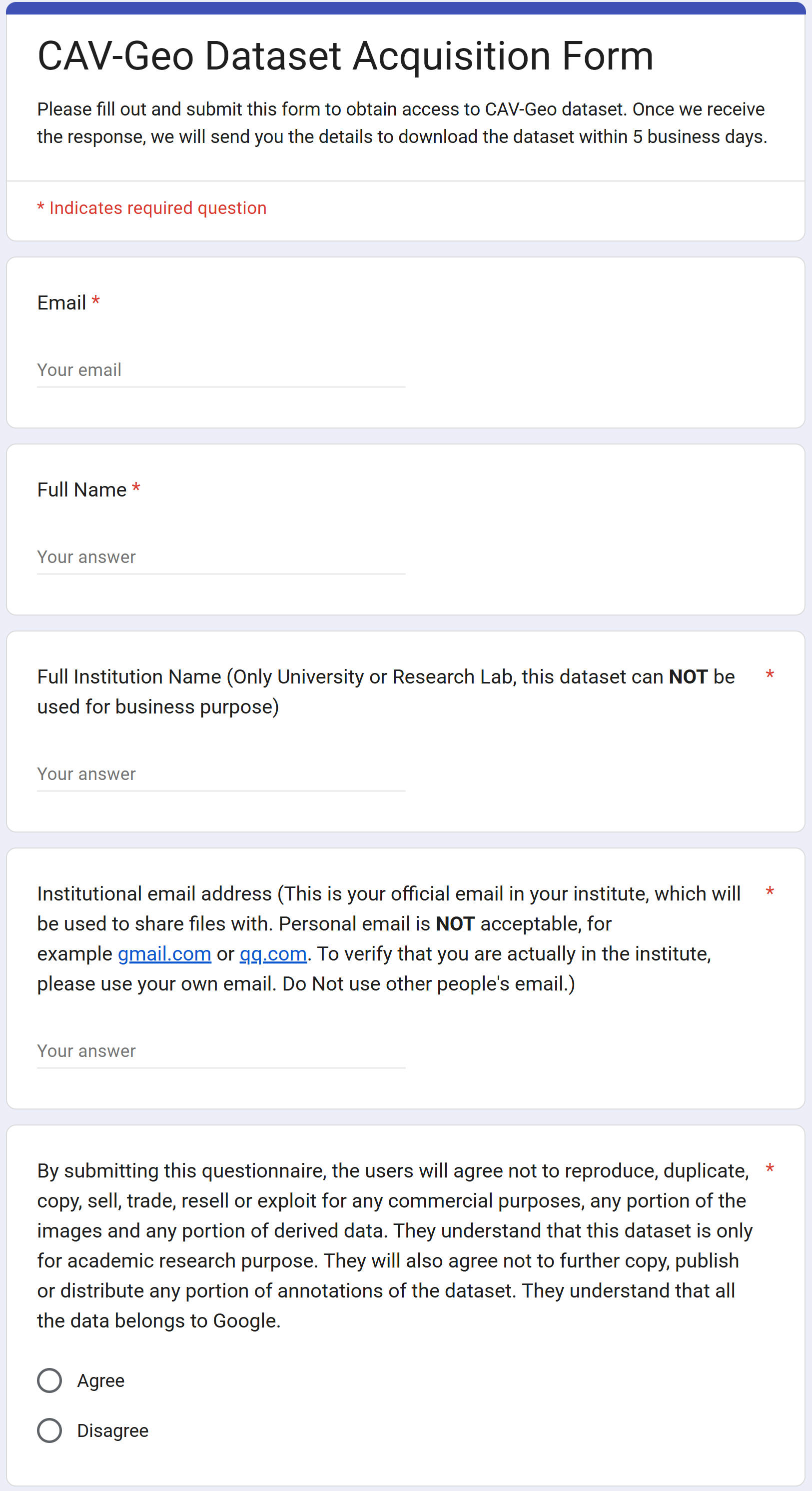}
\captionof{figure}{Google form for application. Images downloaded from Google Maps Platform API belong to Google as their assets.
}
\label{fig:form}
\end{figure}

\FloatBarrier
\subsection{Cross-continental performance across cities}
\label{reb:cities}
To examine whether aggregate gains are concentrated in a few cities, we group the Cross-Continent test queries by their city while retaining the same complete gallery of 162,104 satellite images for every query. Both models use the Cross-Continent Dual+q2q protocol of Appendix~\ref{appendix:training}. The aggregate row matches Table~\ref{tab:reb_cav_controls}. Table~\ref{tab:reb_cities} shows that ProbInfoNCE improves original and edited recall in all five held-out North American cities, supporting the geographic consistency of the aggregate comparison.

\begin{table}[!htbp]
\centering\small
\caption{CAV-Geo Cross-Continent R@1 (\%) by query city, with the full satellite gallery. City-level InfoNCE estimates are normalized separately for Original and FLUX to their respective aggregate recalls.}
\label{tab:reb_cities}
\begin{tabular}{lrcccc}
\toprule
& & \multicolumn{2}{c}{InfoNCE} & \multicolumn{2}{c}{ProbInfoNCE} \\
City & Queries & Original & FLUX & Original & FLUX \\
\midrule
Chicago & 25,479 & 19.71 & 14.85 & \textbf{24.64} & \textbf{19.43} \\
New York & 27,769 & 14.37 & 12.07 & \textbf{16.71} & \textbf{14.28} \\
San Francisco & 28,215 & 21.17 & 18.98 & \textbf{22.95} & \textbf{20.69} \\
Seattle & 23,751 & 17.66 & 14.11 & \textbf{21.55} & \textbf{17.12} \\
Vancouver & 21,567 & 21.47 & 17.02 & \textbf{25.06} & \textbf{20.42} \\
\midrule
All queries & 126,781 & 18.78 & 15.39 & \textbf{22.02} & \textbf{18.32} \\
\bottomrule
\end{tabular}
\end{table}

\FloatBarrier
\section{\texorpdfstring{Understanding the Predicted Uncertainty $\sigma$}{Understanding the Predicted Uncertainty sigma}}\label{appendix:sigma}

The query score $\sigma_q$ in Eq.~\ref{eq:pair_temp} is learned through the retrieval objective and should not be equated with semantic difficulty or appearance-change severity. To examine its relation to retrieval outcomes, we group VIGOR cross-area queries by top-1 correctness. The mean $\sigma_q$ is $0.039$ for correct retrievals and $0.043$ for failures, approximately $10\%$ higher for the latter. This association supports interpreting $\sigma_q$ as retrieval-relevant uncertainty, which can reflect both appearance changes and geographic ambiguity. Editing severity and geographic distinctiveness need not vary together. This aggregate diagnostic does not establish how either factor orders individual queries.

\FloatBarrier
\section{Reproducing PanoBEV}
\label{appendix:reproduce}
PanoBEV~\cite{panorama-bev} open-sourced its CVACT training and evaluation code, as well as the validation split dataset. \textbf{We reproduce the CVACT validation results based on its weights and code, without any modifications by us}. We follow its BEV transform code to transform queries in CVUSA to evaluate CVACT$\rightarrow$CVUSA based on the dataloader provided by Sample4Geo~\cite{deuser2023sample4geo} and weights provided by PanoBEV.

For other training data, since PanoBEV does not open-source the code and weights, we modify the CVACT version to adapt it to other datasets such as CVUSA and VIGOR. We train the models following their settings. We base our reproduction on commit "30afb334a34d0441a807634bbe2c3a8b90958f93" from July 7, 2025.
To verify the correctness of our reproduction, we test the BEV-only case in the VIGOR cross split. We find that R@1 is 45.75, while PanoBEV reports 44.01. This indicates that our reproduction of the BEV-satellite retrieval is \textbf{at least as good as the results reported in PanoBEV}. We also verify the street-view-to-satellite retrieval by evaluating weights provided by Sample4Geo~\cite{deuser2023sample4geo}, which turns out to be correct. In addition, using the provided CVACT weights, we are able to reproduce the results in CVUSA in our codebase with negligible differences. All these indicate the correctness of reproduction. Then we strictly follow their code to add the similarity scores from street-view-satellite and BEV-satellite retrieval, resulting in R@1 = 67.20, as reported in Tab.~\ref{tab:vigor}.

\FloatBarrier
\section{Training Details}
\label{appendix:training}

Our standard protocol uses AdamW~\cite{loshchilov2017decoupled} with label smoothing of 0.1 and a batch size of 128. The CAV-Geo batch-256 protocol is specified below. ConvNeXt-B models initialized with DINOv3-distilled weights are trained for 80 epochs with a learning rate of $10^{-4}$. For the ImageNet-pretrained ConvNeXt-B used by Sample4Geo, we use a learning rate of $10^{-3}$ and train for 40 epochs. Under the standard protocol, we evaluate the final-epoch checkpoint, including in cross-dataset transfer. In our experiments, applying the DINOv3 training schedule ($10^{-4}$, 80 epochs) to the ImageNet-pretrained Sample4Geo model reduces VIGOR R@1 from 77.86 to 77.11 on same-area and from 61.70 to 61.25 on cross-area. We therefore retain the initialization-specific schedules. The controlled InfoNCE and ProbInfoNCE comparisons with the same DINOv3 initialization use the same 80-epoch schedule. Hard negative sampling is performed every 4 epochs. We follow the data augmentation implementation in Sample4Geo. We set $\varepsilon=10^{-6}$ in Eq.~\eqref{eq:pair_temp} for numerical stability. The lightweight MLP has the following architecture:

{\small
\begin{verbatim}
nn.Sequential(
            nn.Linear(1024, 512),
            nn.ReLU(),
            nn.Linear(512, 1),
            nn.Softplus()
        )
\end{verbatim}
}

The input to the MLP is the average-pooled feature before $L_2$-normalization. The MLP has about 0.5M parameters, which is negligible compared to an 88.6M-parameter CNN (ConvNeXt-B). The standard batch-128 experiments use a single NVIDIA H100 GPU with bfloat16 precision. The training strategy is visualized in Fig.~\ref{fig:strategy}.

\paragraph{CAV-Geo batch-256 protocol.}
The full CAV-Geo Dual+q2q models train for 80 epochs with a cosine learning-rate schedule. The matched InfoNCE and ProbInfoNCE models share initialization, original/FLUX training inputs, supervision, batch size, and optimization settings. We select checkpoints by the sum of original-query and FLUX-query R@1 on the test split. The selected Dual+q2q ProbInfoNCE checkpoints are epoch 80 for Cross-Continent and epoch 72 for Same-Area. The Cross-Continent Original-only comparison uses the same batch size, number of epochs, and selection criterion, with original training queries only. Table~\ref{tab:cvgac} reports the full model and Table~\ref{tab:reb_cav_controls} includes the matched comparisons.

The results from our training runs reported in the tables are single-run values rather than averages across seeds. Due to computational constraints, we repeated only the final ProbInfoNCE model with dual-matrix and q2q training on VIGOR cross-area across five training seeds. Its mean R@1 is 70.13, with a standard deviation of 0.13 percentage points. The reported R@1 of 70.10 is a single-run result, not this five-seed mean.

\begin{figure}[!hbp]
\centering
\begingroup
\newcommand{\fixref}[4]{\put(#1,#2){\color[rgb]{1,1,0.898}\rule{0.44301\unitlength}{0.71482\unitlength}}\put(#3,#4){\color{black}\scalebox{0.25593}{\fontsize{10}{10}\selectfont$r$}}}
\begin{overpic}[width=0.95\textwidth]{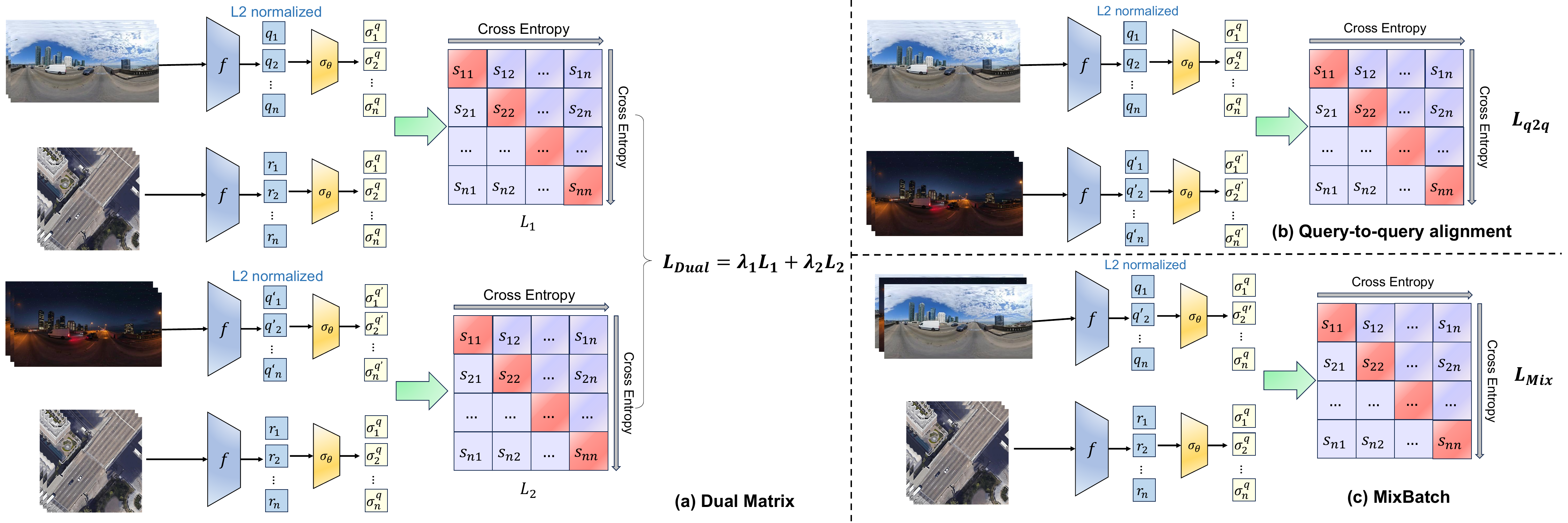}
\fixref{23.863889}{22.961111}{23.882407}{23.130096}
\fixref{23.863889}{21.181944}{23.882407}{21.350930}
\fixref{23.863889}{18.252315}{23.882407}{18.421300}
\fixref{23.950463}{6.097685}{23.968981}{6.266670}
\fixref{23.950463}{4.318796}{23.968981}{4.487781}
\fixref{23.950463}{1.388796}{23.968981}{1.557781}
\fixref{79.294907}{6.770833}{79.313426}{6.939819}
\fixref{79.294907}{4.992130}{79.313426}{5.161115}
\fixref{79.294907}{2.062130}{79.313426}{2.231115}
\end{overpic}
\endgroup
\captionof{figure}{Visualization of our training strategy. (a) Dual Matrix. (b) Query-to-query (q2q) alignment. (c) MixBatch.
}
\label{fig:strategy}
\end{figure}

\FloatBarrier
\section{Additional Qualitative Evaluation}
\label{appendix:qual}
We include additional qualitative comparisons in Fig.~\ref{fig:qaul2} to illustrate Sample4Geo's sensitivity to appearance changes when trained only on clear-weather queries. For night cases, it tends to rank dark satellite images very high to fit the darkness. In the daytime, if there is snow or fog that results in a large portion of white background, it tends to rank white satellite images very high to fit the white background. We also include qualitative evaluations on clean queries in Fig.~\ref{fig:qual3}.

The failure cases are shown in Fig.~\ref{fig:fail}. When the query contains no significant landmarks, the retrievals may fail due to the existence of satellite images with very similar patterns.

\begin{figure}[p]
\centering
\includegraphics[width=0.95\textwidth,height=0.80\textheight,keepaspectratio]{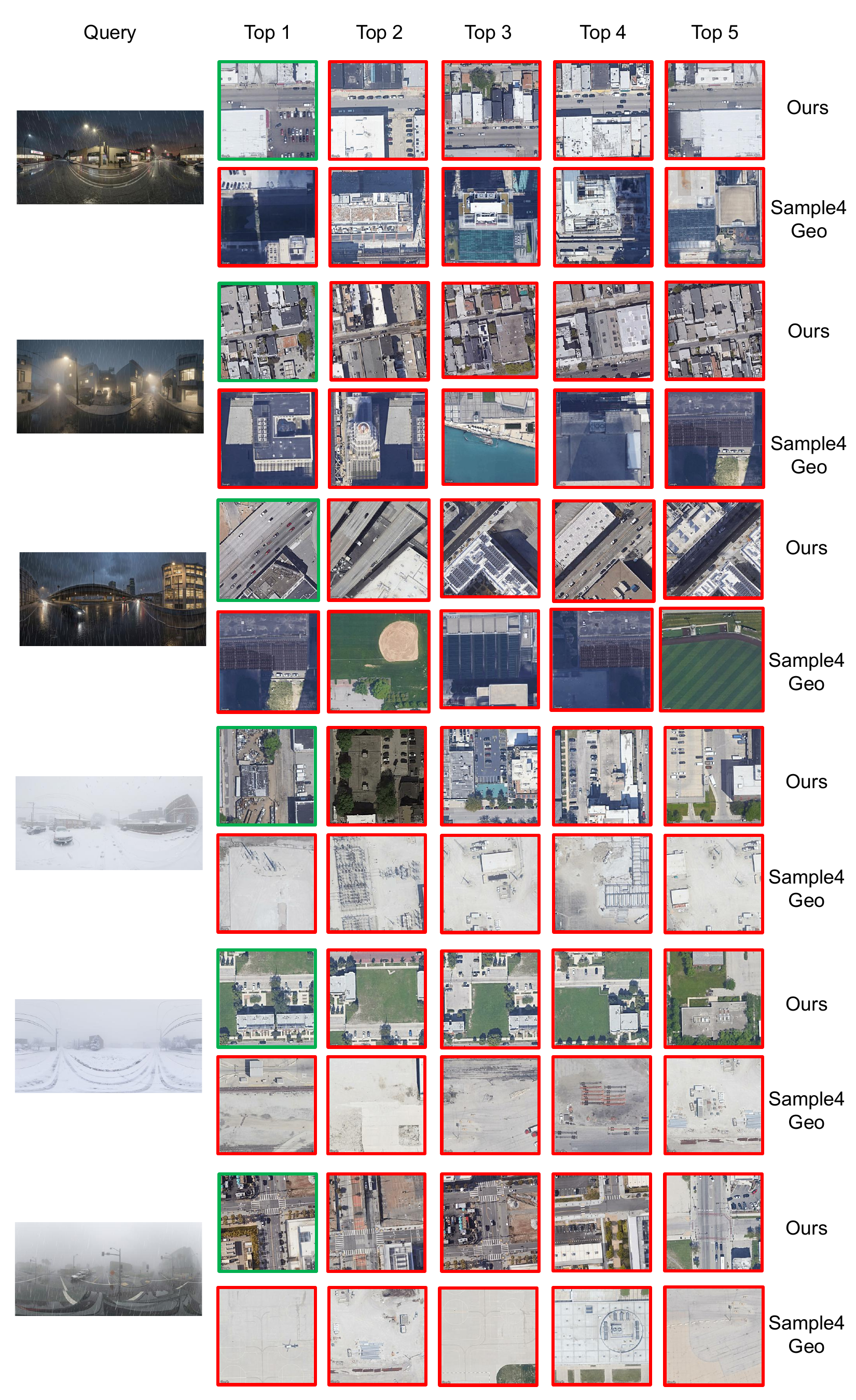}
\captionof{figure}{Additional qualitative results. In edited night, snow, and fog queries, Sample4Geo can rank satellite images with similar broad colors highly, illustrating its sensitivity to appearance changes. Correct results are in \textcolor{green}{green}, and incorrect results are in \textcolor{red}{red}.
}
\label{fig:qaul2}
\end{figure}

\begin{figure}[p]
\centering
\includegraphics[width=0.95\textwidth,height=0.80\textheight,keepaspectratio]{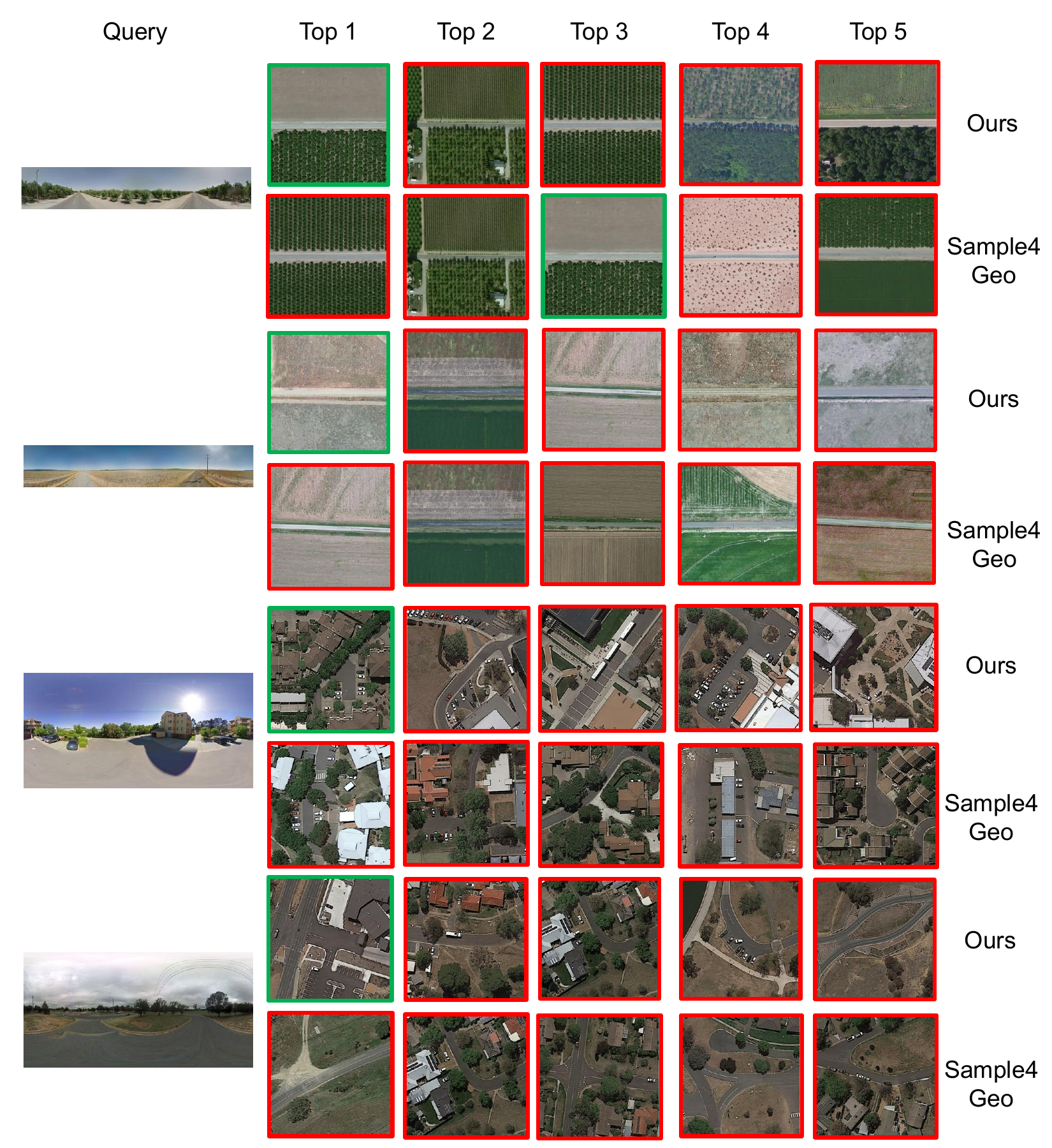}
\captionof{figure}{Additional qualitative results with clean queries. Correct results are in \textcolor{green}{green}, and incorrect results are in \textcolor{red}{red}.
}
\label{fig:qual3}
\end{figure}

\begin{figure}[p]
\centering
\includegraphics[width=0.95\textwidth,height=0.80\textheight,keepaspectratio]{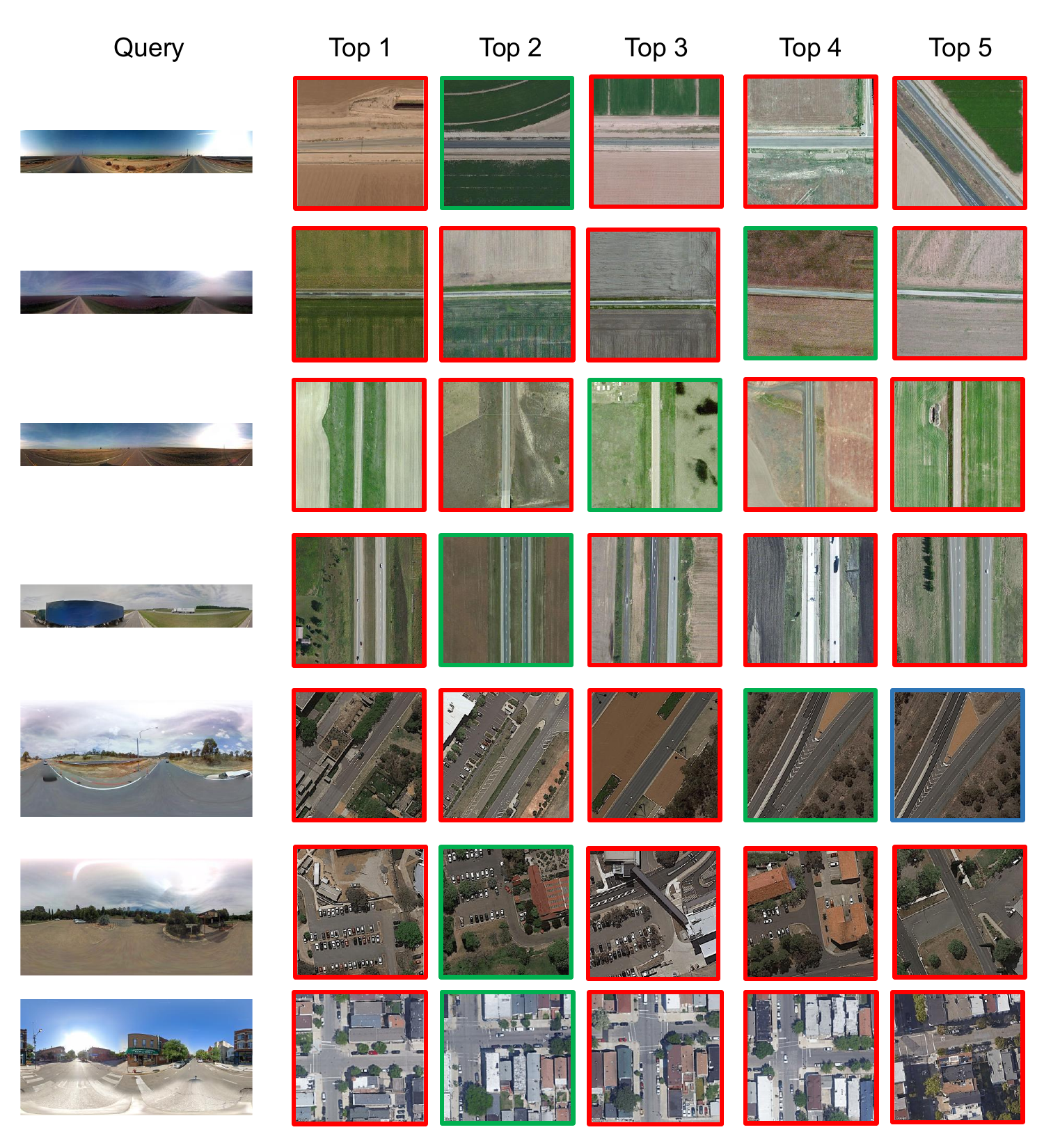}
\captionof{figure}{Failure cases of our method. When the query contains no apparent landmarks, the retrievals fail on satellite images with very similar patterns. Correct results are in \textcolor{green}{green}, and incorrect results are in \textcolor{red}{red}.
}
\label{fig:fail}
\end{figure}

\FloatBarrier
\section{No-change FLUX Editing Control}
\label{appendix:distribution}

To check whether the FLUX generation process itself causes the large drop on weather- and daylight-edited queries, we edit the original clear-weather VIGOR queries with FLUX.2 [klein] 9B~\cite{flux2klein2026} using the prompt \emph{``do not change anything''}. The outputs pass through the full image-editing model while retaining the original clear-weather condition. We evaluate the same Sample4Geo~\cite{deuser2023sample4geo} model on original and no-change edited queries. Tab.~\ref{tab:distribution} shows only small R@1 changes, from 77.86 to 77.71 on VIGOR Same and from 61.70 to 61.21 on VIGOR Cross. Thus, FLUX processing without a weather or daylight change cannot by itself explain the much larger degradation under appearance changes. This control tests the full editing process, not VAE encoding and decoding alone.

\begin{table}[!hbp]
\centering
\tiny
\caption{Sample4Geo evaluated on original clear-weather VIGOR queries and FLUX edits prompted with ``do not change anything''.}
\setlength{\tabcolsep}{1.2pt}
\resizebox{\linewidth}{!}{
\begin{tabular}{l|ccccc|ccccc}
\toprule
\multirow{2}{*}{Method} &
\multicolumn{5}{c|}{VIGOR Same} &
\multicolumn{5}{c}{VIGOR Cross} \\
\cmidrule(lr){2-6}
\cmidrule(lr){7-11}
& R@1 & R@5 & R@10 & R@1\% & Hit Rate
& R@1 & R@5 & R@10 & R@1\% & Hit Rate \\
\midrule
Original clear query
& {77.86} & {95.66} & {97.21} & {99.61} & {89.82}
& {61.70} & {83.50} & {88.00} & {98.17} & {69.87} \\
FLUX no-change edit
& {77.71} & {95.58} & {97.14} & {99.61} & {89.64}
& {61.21} & {83.31} & {87.82} & {98.15} & {69.41} \\
\bottomrule
\end{tabular}
}

\label{tab:distribution}
\end{table}

\FloatBarrier
\section{Limitations and Future Work}
\label{appendx:limitation}
Despite the strong performance, there are limitations due to current technology and our methods.

\textbf{Limitations of current technology.}

\begin{enumerate}
    \item 
        There is currently no reliable automatic detector that can determine whether an image-editing model has altered geographically discriminative cues, such as road layout, building structure, or other persistent scene geometry. To reduce this risk, we visually inspected the 100 examples with the lowest SIFT+RANSAC inlier ratio, the 100 examples with the lowest CLIP similarity, the 100 examples with the lowest DINOv3 similarity, and 100 randomly sampled examples. We did not observe cases in which major geographically discriminative cues were changed. Nevertheless, subtle editing artifacts may still exist, and developing automatic detectors for geolocation-preserving image editing remains an important direction for future work.

    \item 
       Generating and evaluating every combination of weather and daylight conditions for every query is computationally expensive, as it would require multiple edited versions of each query and substantially increase storage, training, and inference costs. Although image editing can be made deterministic by fixing random seeds, generating the full dataset remains costly. In our pipeline, the distilled FLUX.2 [klein] 9B model~\cite{flux2klein2026} requires days to weeks of H100 computation to produce appearance-edited images at the scale of CAV-Geo. Therefore, we generate one appearance-edited counterpart for each original query and leave exhaustive multi-condition generation as future work.
    \item 
        To our knowledge, there is no public CVGL benchmark with geographically aligned, same-location panoramas captured across diverse real weather and daylight conditions at meaningful scale. Repeated acquisition and verification across locations, times, and weather conditions make such pairs especially costly to collect. That constraint motivates controlled editing. Original-query and cross-editor evaluations characterize retrieval under the tested conditions, and naturally captured appearance shifts remain an important direction for evaluation.
\end{enumerate}

\textbf{Limitations of our method.} ProbInfoNCE does not decouple $v,a,\xi$ at the algorithmic level. It handles the general variation in the feature space where everything is mixed up. The decoupling is performed at the data level, such as appearance variation introduced by us, BEV transforms proposed by \citet{panorama-bev}, and the equirectangular-to-perspective transformation used by \citet{zhang2026geo}. Decoupling these variations or identifying other types of variation will be beneficial for future research.

\textbf{Future work.} We are not able to properly include seasonal changes, but instead integrate winter as snowy weather. The reason is that the seasonal behavior is very different from city to city, country to country, and continent to continent. In some cities, such as those in Southern California, we cannot even tell the seasonal change without feeling the temperature. In some cities, such as New York City, there are golden and red maple leaves in the fall, but this is a specific characteristic of maples. Therefore, we are unable to include seasonal change in a systematic and realistic way at this point. We leave this as potential future work to enrich the appearance variation.

We do not apply weather or daylight variations to the reference satellite images because this setting is less aligned with practical cross-view geo-localization. In real retrieval systems, the reference set is usually a \textbf{fixed offline database}: satellite images are collected, curated, and indexed in advance, and are expected to be relatively stable and high-quality. In contrast, the query image is captured by the user at test time, and is therefore naturally affected by uncontrolled weather, illumination, season, and time-of-day changes. Thus, the main practical robustness challenge lies on the query side rather than the reference side.

Moreover, adverse conditions are not symmetric across ground and satellite views. Rain, fog, snow, and nighttime directly affect the visibility, texture, and color distribution of ground-view images, while satellite images are top-down and typically selected to avoid severe degradation. Applying the same synthetic appearance edits to satellite references may therefore introduce unrealistic artifacts and confound the evaluation, making it measure robustness to artificial reference corruption rather than realistic query-side appearance variation.

Training with edited satellite references is a possible extension, but it would introduce additional engineering and loss-balancing complexity. If both queries and references have original and augmented versions, the objective may need to balance terms such as $\mathcal{L}(q^o,r^o)$, $\mathcal{L}(q^a,r^o)$, $\mathcal{L}(q^o,r^a)$, $\mathcal{L}(q^a,r^a)$, $\mathcal{L}(q^a,q^o)$, and $\mathcal{L}(r^a,r^o)$. This requires further tuning of loss weights. Due to resource constraints, we focus on the practically motivated query-side appearance variation and leave reference-side augmentation as a direction for future work.

\FloatBarrier
\section{Broader Impact}
\label{appendx:broader}
The proposed CVGL model may have positive societal impacts by improving visual localization in applications such as GPS retrieval, disaster response, map updating, and emergency localization. For example, cross-view matching can provide an additional localization cue when GPS signals are unavailable, noisy, or unreliable, and may help emergency responders quickly identify locations from ground-view images after disasters. It can also support map maintenance by matching ground-level observations with aerial imagery to detect outdated or changed geographic information.

However, the model may also introduce negative societal risks if misused. Since CVGL aims to infer geographic location from visual content, it could be used to identify sensitive or private locations from personal images, including homes, workplaces, hospitals, shelters, or other places where individuals may not expect location disclosure. It could also be misused for surveillance, stalking, or unauthorized tracking, especially when applied to images shared online. These potential risks are inherent to the CVGL task rather than specific to our method. Following common practice in this research area, we adopt a controlled dataset-release process for academic and research-only, non-commercial use, with access governed by a user agreement that restricts redistribution and improper use. We also encourage future work on privacy-preserving CVGL, misuse detection, and deployment safeguards for real-world localization systems.

\clearpage
\endgroup
\end{document}